\PassOptionsToPackage{svgnames}{xcolor}
\documentclass[letterpaper]{article}
\usepackage[preprint]{aaai2027} 
\usepackage[hyphens]{url} 
\usepackage{graphicx} 
\usepackage{natbib} 
\usepackage{caption} 
\usepackage{amsmath}
\usepackage{amsfonts}
\usepackage{booktabs}
\usepackage{siunitx}
\usepackage{multirow}
\usepackage{xcolor}
\usepackage{colortbl}
\usepackage{mathtools}
\usepackage{placeins}
\usepackage[ruled]{algorithm2e}

\newcommand{\method}{\textsc{Defect}}

\title{\method{}: Query-Calibrated Mixed-Precision KV Cache Compression \\ for Long-Context LLM Serving}
\author{
    Hongyu Su\textsuperscript{\rm 1},
    Kun Quan\textsuperscript{\rm 1},
    Shuai Zhang\textsuperscript{\rm 3},
    Zuchao Li\textsuperscript{\rm 2}\corresponding,
    Haojun Ai\textsuperscript{\rm 3},
    Baoyuan Qi\textsuperscript{\rm 4}
}
\affiliations{
    \textsuperscript{\rm 1}School of Computer Science, Wuhan University, Wuhan, China\\
    \textsuperscript{\rm 2}School of Artificial Intelligence, Wuhan University, Wuhan, China\\
    \textsuperscript{\rm 3}School of Cyber Science and Engineering, Wuhan University, Wuhan, China\\
    \textsuperscript{\rm 4}Xiaomi, Beijing, China\\
    \{suhy2024,quank123wip,shuaizhang,zcli-charlie,aihj\}@whu.edu.cn, qibaoyuan@xiaomi.com
}

\begin{document}

\maketitle
\pagestyle{plain}
\begingroup
\renewcommand{\thefootnote}{}
\footnotetext{Accepted at AAAI 2027.}
\endgroup

\begin{abstract}
Long-context LLM serving is increasingly constrained by the memory capacity and bandwidth required to store and stream the KV cache. Existing low-bit KV-cache methods often apply rotations to keys or allocate precision heuristically for each key dimension, although key errors affect attention scores through the distribution of incoming queries and RoPE couples key dimensions in fixed two-dimensional pairs. We present \method{}, a query-calibrated mixed-precision KV-cache compression system for efficient long-context LLM serving. \method{} uses each pre-RoPE coordinate pair as the common unit for codebook learning, precision allocation, storage layout, and fused decoding. During offline calibration, it learns candidate two-dimensional codebooks for every RoPE pair and weights their reconstruction errors by query energy. A global allocation solver then assigns mixed precision across all heads under a configurable target key-cache budget. At runtime, \method{} stores pair-major label bands and reconstructs keys inside a fused Triton attention decoder. At 2.13 bits per element (BPE) for the KV cache, \method{} remains competitive with compressed baselines operating at 2.41--4.61 BPE on retrieval and reasoning tasks while reducing measured KV-cache storage by $7.33\times$ relative to the BF16 cache. On a single NVIDIA A800, end-to-end measurements show up to $1.59\times$ speedup at large batch sizes, while \method{} supports longer contexts within the same memory budget. Overall, \method{} offers a favorable rate--quality frontier for KV cache quantization.
\end{abstract}

\begin{links}
    \link{Code \& Technical appendices}{https://github.com/Shyanko/DefectQuant}
\end{links}

\section{Introduction}

Transformer decoding stores the keys and values of all preceding tokens in a KV cache to avoid repeated projection work \citep{vaswani2017attention,kwon2023pagedattention}. For $L$ layers, $H_{kv}$ KV heads, head dimension $D$, sequence length $T$, and element width $w$, one sequence requires $2LH_{kv}DTw$ bits. Unlike the fixed model weights, this allocation grows linearly with context length and batch size, and every decoding step streams the historical states. For KV-cache compression, established directions are per-token quantization of values and per-dimension quantization of pre-RoPE keys. We follow these basic settings.

However, the distributions of the various dimensions of the key cache differ significantly, so the errors of fixed-precision quantization will be amplified in dimensions with more dispersed distributions. Then a key residual contributes to scores through future queries, so each dimension has a different weight depending on the corresponding dimension of the queries. Moreover, RoPE transforms coordinates in fixed two-dimensional pairs \citep{su2024roformer}, so treating coordinates independently misaligns both quantization and execution with attention's paired computation. We also found that most pre-RoPE key marginals remain similar across domains.

\begin{figure*}[t]
\centering
\includegraphics[width=\textwidth]{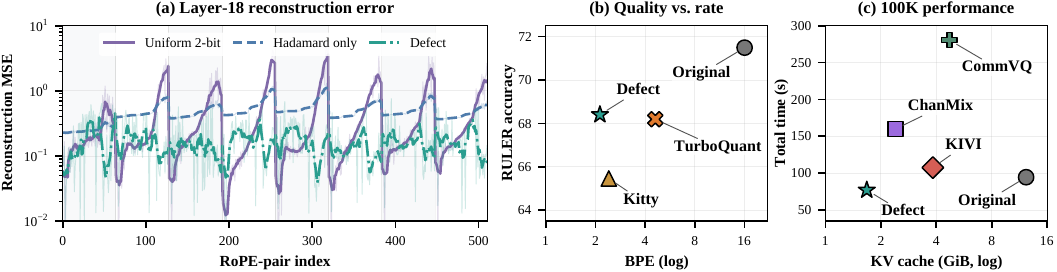}
\caption{Reconstruction error, long-context quality, and cache efficiency. (a) Unweighted Qwen3-8B layer-18 reconstruction MSE in original RoPE-pair order. Faint pair traces are overlaid with seven-pair, within-head geometric moving averages. Uniform and Hadamard-only use 2-bit scalar codebooks; \method{} plots pair-codebook MSE at $B_{\mathrm{key}}=2.0$. (b) Qwen3-8B average RULER point estimates versus the asymptotic historical-region K/V rate on a logarithmic horizontal axis; each marker is one evaluated operating point. (c) Llama3.1-8B total time versus measured persistent KV-cache storage at 100K prefill and 1,024 decode tokens; the shared 15.0-GiB model weights are excluded.}
\label{fig:overview}
\end{figure*}

These observations motivate using the pre-RoPE pair as the common unit for representation, offline calibration, and query-energy-aware precision allocation. \method{} aligns them in a computation-friendly way: calibration scores candidate pre-RoPE pair codebooks, model-wide allocation selects widths for the same pairs, and fused decoding consumes the resulting pair-major labels inside transposed key pages. Figure~\ref{fig:overview} connects pair-level error to quality and system cost. Learned codebooks and global allocation reduce the high-error tail so \method{} performs well on the quality benchmarks, and end-to-end measurements demonstrate the practical effects of the system design.

Our central contribution is to align calibration, allocation, and execution around one pre-RoPE key-pair unit:
\begin{itemize}
    \item We derive a query-calibrated surrogate from expected attention-score distortion, combining query energy, RoPE averaging, and measured residuals to guide selection among candidate codebooks learned at different bit widths for each individual RoPE pair.
    \item We use dynamic programming to assign widths to these executable pair candidates across all layers and heads, exactly minimizing the additive surrogate under a configurable key-cache budget.
    \item We implement this design with pair-major storage in a transposed cache page and a fused Triton decoder \citep{tillet2019triton} that computes attention directly from the labels, without materializing dense keys.
\end{itemize}

\section{Related Work}

\subsection{KV-Cache Representations}

KV-cache compression reduces the storage and bandwidth required for autoregressive inference through low-bit representations, redundancy reduction, and compact latent states. KIVI, KVQuant, GEAR, and KV1Bit explore asymmetric quantization, calibrated representations, error correction, and coupled quantization \citep{liu2024kivi,hooper2024kvquant,kang2024gear,zhang2024kv1bit}. QuaRot and TurboQuant further investigate rotation-based low-bit representations \citep{ashkboos2024quarot,zandieh2026turboquant}. XQuant combines data-free calibration with cross-layer compression to achieve ultra-low equivalent KV-cache bit widths \citep{yang-etal-2025-xquant}. SpindleKV combines codebook-based replacement in shallow layers with attention-based eviction in deep layers  \citep{tang-etal-2025-spindlekv}.

RoPE introduces additional structure into compressed key representations. KV-Latent reduces K/V dimensions and adapts RoPE frequency sampling to stabilize the resulting lower-dimensional states \citep{luohe-etal-2025-kv}. CommVQ constructs vector quantizers that commute with RoPE rotations \citep{li2025commvq}. PolarQuant represents post-RoPE coordinate pairs using quantized radii and angles \citep{wu2025polarquant}. These methods connect cache representation to the positional transformations used by attention.

\subsection{Precision Allocation}

Mixed-precision methods exploit variation in sensitivity across cache components. KVTuner, ZipCache, ChanMix, and Kitty allocate precision across layers, tokens, or channels \citep{li2025kvtuner,he2024zipcache,liao2026chanmix,xia2026kitty}. MixKVQ uses running post-RoPE query magnitudes to route scalar key channels among INT2, INT4, and BF16 \citep{zhang2026mixkvq}. RateQuant fits rate--distortion curves and allocates precision at attention-head granularity \citep{zuo2026ratequant}. Block-GTQ assigns precision to RoPE blocks using marginal Q/K moments and analytic TQ-MSE distortion, with allocation performed within each layer and KV head \citep{liang2026blockgtq}. These approaches establish the importance of both the sensitivity metric and the granularity of allocation. \method{} evaluates different-bit-width codebooks for each pre-RoPE pair using query energy and measured codebook residuals, then jointly selects their widths under one budget spanning all layers and KV heads.

\subsection{Efficient Cache Execution}

Realizing inference gains from compressed representations requires compatible storage layouts and attention kernels. KVQuant and BitDecoding integrate low-bit reconstruction into attention execution \citep{hooper2024kvquant,du2026bitdecoding}. CommVQ and PolarQuant exploit codebook structure or lookup tables to evaluate compressed keys \citep{li2025commvq,wu2025polarquant}. Block-GTQ groups post-RoPE blocks by width for packed serving \citep{liang2026blockgtq}, and SAW-INT4 combines uniform INT4 quantization, structured Hadamard rotation, and fused paged execution \citep{jia2026sawint4}. \method{} aligns representation, allocation, and execution around the same pre-RoPE pair: pair-major bands store mixed-width labels, and a fused decoder reconstructs pair codewords and applies RoPE inside attention. This alignment connects the calibrated allocation objective directly to the deployed cache format.
\section{Preliminaries}

\subsection{KV Cache and Asymmetric Quantization}

In a decoder-only Transformer, each layer $\ell$ maps the hidden state of token $j$ to query, key, and value vectors through learned linear projections \citep{vaswani2017attention}:
\begin{equation}
\label{eq:qkv-projections}
\begin{aligned}
q_j^{(\ell)}&=h_j^{(\ell)}W_Q^{(\ell)},&
k_j^{(\ell)}&=h_j^{(\ell)}W_K^{(\ell)},\\
v_j^{(\ell)}&=h_j^{(\ell)}W_V^{(\ell)}.
\end{aligned}
\end{equation}
Queries and keys determine attention weights. Values provide the information aggregated from the attended positions.

Grouped-query attention lets multiple query heads share one K/V head \citep{ainslie2023gqa}. For a causal query at position $t$, one head computes
\begin{equation}
\label{eq:attention}
\begin{aligned}
s_{tj}=\frac{q_t^\top k_j}{\sqrt D},\qquad
o_t=\sum_{j\leq t}\operatorname{softmax}(s_t)_jv_j .
\end{aligned}
\end{equation}

\begin{figure}[!t]
\centering
\includegraphics[width=0.98\linewidth]{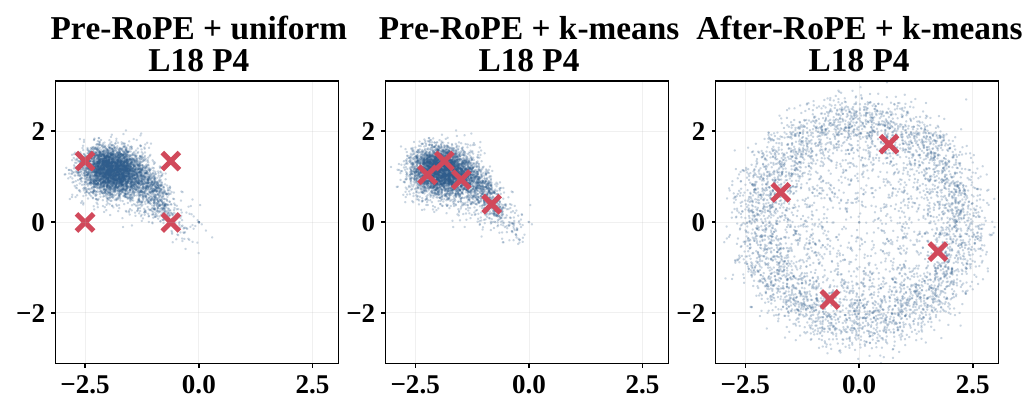}
\caption{Codeword placement for one RoPE pair. Independent scalar quantization places low-bit codewords at Cartesian-product corners; pre-RoPE 2D k-means follows the observed data mass. Post-RoPE clustering must cover position-dependent rotations.}
\label{fig:pair-codebook-motivation}

\end{figure}

Prefill computes and caches prompt keys and values; decoding appends new states and reuses the cache to avoid recomputing past projections. Cache storage grows linearly with context length and batch size, and each decoding step reads the accumulated states, increasing memory and bandwidth demands.

K/V activation patterns motivate asymmetric quantization. KIVI quantizes keys per channel to accommodate persistent outlier channels and values per token to capture token-dependent variation \citep{liu2024kivi}. Key errors perturb query--key attention scores, and value errors affect attention-weighted outputs.

\method{} uses per-token affine INT2 quantization for values with feature-group size $G_{\mathrm{value}}\in\{16,32,64,128\}$. Each group stores an FP8 E4M3FNUZ scale and zero point, halving metadata storage relative to BF16. The resulting rate is $2+16/G_{\mathrm{value}}$ bits per scalar, or 2.25 bits at the default $G_{\mathrm{value}}=64$. The technical appendices evaluate FP8 metadata accuracy. Keys use query-calibrated RoPE-pair codebooks and mixed-precision allocation, detailed next.

\subsection{Rotary Position Embeddings}

Under the split-half layout used by the evaluated checkpoints, RoPE couples coordinate $d$ with $d+D/2$ through a position-dependent orthogonal rotation $R_{p,d}$ \citep{su2024roformer}. For a pair $x=(x_d,x_{d+D/2})$, Eq.~\eqref{eq:rope-relative} gives the relative-position identity.
\begin{equation}
\label{eq:rope-relative}
(R_{t,d}q)^\top(R_{j,d}k)=q^\top R_{j-t,d}k .
\end{equation}
Pre-RoPE quantizers avoid fitting position-dependent rotated distributions \citep{hooper2024kvquant}. A pre-RoPE codebook is position independent because the decoder applies rotation after lookup. Since RoPE couples pair coordinates in reconstruction and execution, we use the pair for codebook learning, allocation, cache layout, and decoding. Figure~\ref{fig:pair-codebook-motivation} shows a 2-bit pair codebook placing four centers near observed mass, while independent 1-bit scalars spend the same rate on Cartesian-product corners.

\begin{figure}[!t]
\centering
\includegraphics[width=0.98\linewidth]{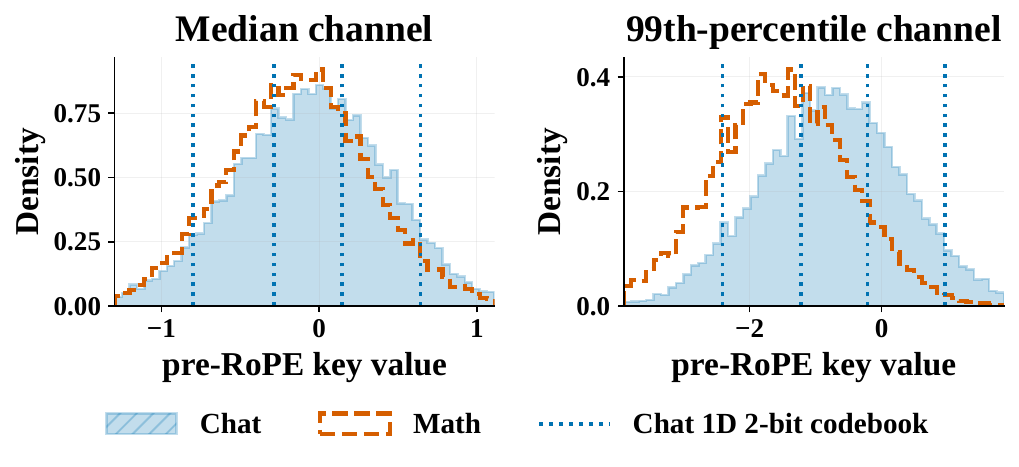}
\caption{Chat--Math pre-RoPE key distributions at median and 99th-percentile channel-wise KS ranks. Each domain contributes 32,768 tokens. Blue dotted lines mark the four Chat-fitted 1D k-means centers of a 2-bit codebook.}
\label{fig:calibration-stability}

\end{figure}

\section{Method}

\subsection{Calibration Data and Distribution Stability}

Offline calibration avoids collecting activations and refitting every layer, KV head, and pair at deployment. Figure~\ref{fig:calibration-stability} compares Qwen3-8B channels calibrated on the Chat and Math splits of Llama-Nemotron-Post-Training-Dataset \citep{bercovich2025llamanemotron}. Across 36 layers and 1,024 KV channels per layer, the channel-wise two-sample KS statistic has median 0.081 and 99th percentile 0.293; only 0.82\% of channels exceed 0.30. Thus, most pre-RoPE key marginals remain similar across these domains, supporting offline calibration.

We use 16 Wikitext-2 training windows of 2,048 tokens for shared offline calibration \citep{merity2017pointer}. We collect keys and queries after model-native Q/K normalization and before RoPE, fit the codebooks and allocation once, and reuse them across prompts, tasks, and context lengths. In the ablation experiment section, Table~\ref{tab:calibration-ablation} evaluates the resulting downstream sensitivity to calibration-corpus choice.

\subsection{RoPE-Pair Codebooks}

For every layer, KV head, and split-half RoPE pair $i=(d,d+D/2)$, \method{} learns a two-dimensional codebook for each candidate width $b\in\{1,2,4,8\}$ by minimizing Eq.~\eqref{eq:pair-codebook}.
\begin{equation}
\label{eq:pair-codebook}
    e_{i,b}=\min_{\substack{C\subset\mathbb{R}^2\\|C|=2^b}}
    \frac{1}{N}\sum_{n=1}^{N}\min_{c\in C}
    \lVert k_i^{(n)}-c\rVert_2^2,
\end{equation}
where $C_{i,b}$ is the fitted codebook. We use Lloyd iterations with greedy k-means++ initialization \citep{lloyd1982least,arthur2007kmeanspp}; the technical appendices give fitting details. Each stored index identifies a two-dimensional codeword that reconstructs both coordinates of a RoPE pair. RoPE is then applied to the reconstructed pair using the token's position, allowing the codebook for each pair to be shared across all token positions.

\begin{figure}[t]
\centering
\includegraphics[width=0.98\linewidth]{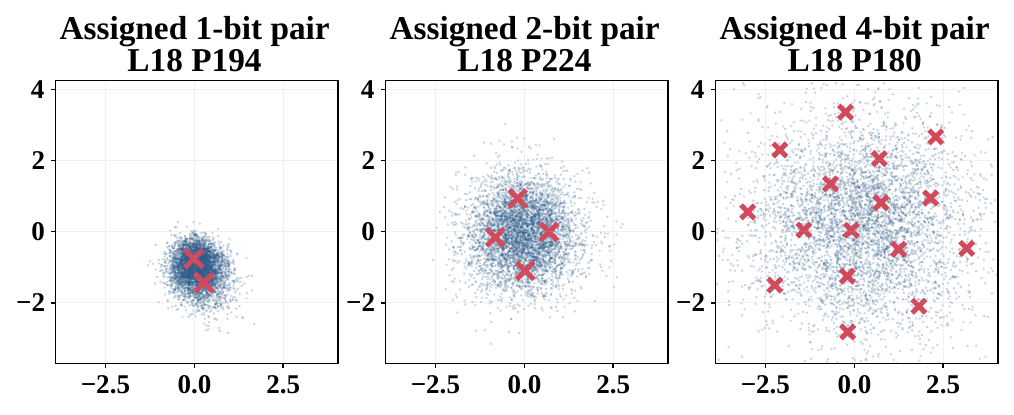}
\caption{Example Qwen3-8B RoPE pairs assigned 1, 2, and 4 bits. Markers show the learned pair codebooks over calibrated pre-RoPE samples.}
\label{fig:mixed-precision-pairs}
\end{figure}

\subsection{Query-energy-weighted Cost}

Key quantization affects attention through the interaction between reconstruction residuals and incoming queries. We therefore evaluate each candidate pair codebook by its contribution to attention-score distortion. Fix one layer and KV head, and let $\mathcal G$ denote the query heads sharing that KV head. For a width assignment $\mathbf b$, define the residual of cached pair $i$ at position $j$ as
\begin{equation}
\delta\mathbf k_{j,i,b_i}
=\mathbf k_{j,i}-\widehat{\mathbf k}_{j,i,b_i},
\end{equation}
where the reconstructed pair is the nearest codeword in $C_{i,b_i}$. The relative-position identity of RoPE gives the score error
\begin{equation}
\Delta s_{tj,h}(\mathbf b)
=\frac{1}{\sqrt D}\sum_i
\mathbf q_{t,h,i}^{\top}
R_{j-t,i}\delta\mathbf k_{j,i,b_i}.
\end{equation}
Our objective sums the expected squared score errors over the shared query heads:
\begin{equation}
\mathcal J(\mathbf b)
=\mathbb E\!\left[
\sum_{h\in\mathcal G}
\bigl(\Delta s_{tj,h}(\mathbf b)\bigr)^2
\right].
\end{equation}
The expectation is over activations and causal query--key positions. The model-wide objective further sums these errors over layers and KV heads.

Expanding the square introduces interactions between different RoPE pairs. We drop these cross-pair terms to obtain an additive surrogate. At relative offset $r=t-j$, the contribution of pair $i$ with candidate width $b$, before the common factor $1/D$, is
\begin{equation}
\varepsilon_{i,b}(r)
=\mathbb E\!\left[
\sum_{h\in\mathcal G}
\left(
\mathbf q_{h,i}^{\top}R_{-r,i}
\delta\mathbf k_{i,b}
\right)^2
\right].
\end{equation}
We then approximate the joint query--residual moments by products of their separately estimated second moments, yielding $\widetilde\varepsilon_{i,b}(r)$. This second approximation allows us to combine shared query statistics with the measured residuals of each candidate codebook.

\begin{algorithm}[t!] 
\caption{Offline calibration and allocation}
\label{alg:offline-calibration}
\small
\renewcommand{\arraystretch}{1.04}
\resizebox{\hsize}{!}{\begin{tabular}{@{}r@{\hspace{0.45em}}p{0.89\linewidth}@{}}
 & \textbf{Input:} calibration set $\mathcal D_{\rm cal}$; widths $\mathcal W=\{1,2,4,8\}$; $B_{\mathrm{key}}$\\
 & \textbf{Output:} allocation artifact $\mathcal A$ with pair-major band order $\pi$\\[1pt]
1 & $\{k_i^{(n)},q_i^{(n)}\}_{n=1}^{N}\leftarrow
\operatorname{PreRoPE}(\mathcal D_{\rm cal})$, $i=1,\ldots,M$\\
2 & \textbf{for} $i=1,\ldots,M$ \textbf{do}\\
3 & \quad $q_i\leftarrow N^{-1}\sum_n
\sum_{h\in\mathcal G(i)}\|q_{h,i}^{(n)}\|_2^2$
\hfill $\triangleright$ query energy\\
4 & \quad \textbf{for} $b\in\mathcal W$ \textbf{do}\\
5 & \qquad $C_{i,b}\leftarrow
\operatorname{KMeans}(\{k_i^{(n)}\}_{n=1}^{N},2^b)$\\
6 & \qquad $e_{i,b}\leftarrow N^{-1}\sum_n
\min_{c\in C_{i,b}}\|k_i^{(n)}-c\|_2^2$\\
7 & \qquad $E_{i,b}\leftarrow\tfrac12 q_i e_{i,b}$\\
8 & \quad \textbf{end for}\\
9 & \textbf{end for}\\
10 & $\mathbf b^\star\leftarrow
\arg\min_{\substack{b_i\in\mathcal W\\\sum_i b_i=2MB_{\mathrm{key}}}}
\sum_{i=1}^{M}E_{i,b_i}$
\hfill $\triangleright$ global DP\\
11 & $\mathcal A\leftarrow
\operatorname{Serialize}(\{C_{i,b}\},\mathbf b^\star,
\pi,\mathrm{offsets})$\\
\end{tabular}}

\end{algorithm}

\begin{algorithm}[t!]
\caption{Runtime update and fused attention}
\label{alg:runtime-cache}
\small
\renewcommand{\arraystretch}{1.04}
\resizebox{\hsize}{!}{\begin{tabular}{@{}r@{\hspace{0.45em}}p{0.89\linewidth}@{}}
 & \textbf{Input:} artifact $\mathcal A$; prefill K/V; \\
 & \quad decode stream $\{q_t^{\rm post},k_t^{\rm post},v_t\}$; $G_{\mathrm{value}}$; \\
 & \quad $S=32$, $R=P=128$\\
 & \textbf{Output:} hybrid cache $\mathcal H=(\mathcal H_s,\mathcal H_q,\mathcal H_r)$; output $o_t$\\[1pt]
1 & $(\mathcal H_s,\mathcal H_q,\mathcal H_r)\leftarrow
\operatorname{InitializePrefill}(K,V;\mathcal A,S,R,P)$\\
2 & \textbf{for} decode step $t$ \textbf{do}\\
3 & \quad $\mathcal H_r\leftarrow\mathcal H_r\oplus(k_t^{\rm post},v_t)$\\
4 & \quad \textbf{if} $|\mathcal H_r|=R+P$ \textbf{then}\\
5 & \qquad $J\leftarrow\operatorname{oldest}_{P}(\mathcal H_r)$;
$\tilde k_J\leftarrow\operatorname{InverseRoPE}(k_J^{\rm post})$\\
6 & \qquad $z_{j,i}^{K}\leftarrow
\arg\min_{c\in C_{i,b_i^\star}}\|\tilde k_{j,i}-c\|_2^2$,
$j\in J$\\
7 & \qquad $\mathcal H_q^K\leftarrow\mathcal H_q^K\oplus
\operatorname{PackByWidth}(\{z_{j,i}^{K}\})$\\
8 & \qquad $\mathcal H_q^V\leftarrow\mathcal H_q^V\oplus
\operatorname{QuantV}_{G_{\mathrm{value}},\mathrm{int2/FP8}}(v_J)$\\
9 & \qquad $\mathcal H_r\leftarrow\mathcal H_r\setminus J$\\
10 & \quad \textbf{end if}\\
11 & \quad $\mathcal S\leftarrow\emptyset$\\
12 & \quad \textbf{for} page $\mathcal B\in\mathcal H_q$ \textbf{do}\\
13 & \qquad $(s_{t,\mathcal B},\hat V_{\mathcal B})\leftarrow
\operatorname{FusedPageDecode}(q_t^{\rm post},\mathcal B;\mathcal A)$\\
14 & \qquad $\mathcal S\leftarrow\mathcal S\cup
\{\operatorname{PageStats}(s_{t,\mathcal B},\hat V_{\mathcal B})\}$\\
15 & \quad \textbf{end for}\\
16 & \quad $\mathcal S\leftarrow\mathcal S\cup
\{\operatorname{DenseStats}(q_t^{\rm post},\mathcal H_s\cup\mathcal H_r)\}$\\
17 & \quad $o_t\leftarrow\operatorname{OnlineSoftmaxMerge}(\mathcal S)$\\
18 & \textbf{end for}\\
\end{tabular}}

\end{algorithm}

We estimate the query energy of each pair from $N$ calibration samples:
\begin{equation}
q_i=\frac{1}{N}\sum_{n=1}^{N}
\sum_{h\in\mathcal G}
\left\|\mathbf q_{h,i}^{(n)}\right\|_2^2.
\end{equation}
The codebook error $e_{i,b}$ is the mean squared reconstruction residual defined above. Thus, $q_i$ measures sensitivity to incoming queries, and $e_{i,b}$ measures the distortion introduced by a particular bit-width candidate for that pair.

To account for RoPE, we average the factorized pair cost over causal offsets. In a window of $L$ tokens, offset $r$ occurs $L-r$ times among the $L(L+1)/2$ causal pairs. The finite-window cost and its long-window limit are
\begin{equation}
\begin{aligned}
E_{i,b}^{(L)}
&=\sum_{r=0}^{L-1}
\frac{2(L-r)}{L(L+1)}
\widetilde\varepsilon_{i,b}(r),\\
E_{i,b}
&\coloneqq\lim_{L\to\infty}E_{i,b}^{(L)}
=\frac{1}{2}q_i e_{i,b}.
\end{aligned}
\end{equation}
Under the moment factorization, long-window RoPE averaging gives equal weight to the two coordinates, producing the $1/2$. We use this length-independent cost for allocation:
\begin{equation}
\widetilde{\mathcal J}(\mathbf b)
=\frac{1}{D}\sum_i E_{i,b_i}.
\end{equation}
The common factor $1/D$ does not affect the selected assignment. The resulting cost scores different-bit-width codebooks for each individual pair and supports their joint selection under a model-wide budget.

Our ablation studies validate the resulting surrogate through equal-budget assignment rankings and evaluate the downstream effect of the averaging horizon in Table~\ref{tab:rope-error-ablation}.

\begin{figure}[t]
\centering
\includegraphics[width=0.98\linewidth]{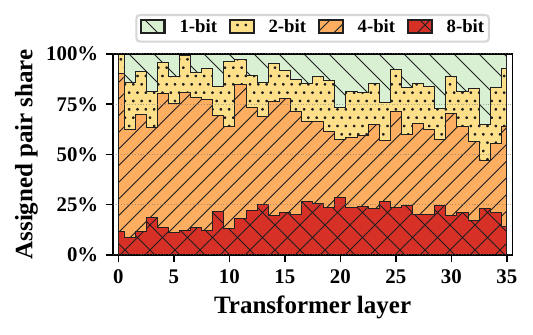}
\caption{Layer-wise proportions of 1-, 2-, 4-, and 8-bit RoPE pairs under Qwen3-8B model-wide allocation. All layers share one model-wide label budget, and the displayed assignment minimizes the offline surrogate objective.}
\label{fig:layer-allocation}
\end{figure}

\begin{figure}[t]
\centering
\includegraphics[width=0.98\linewidth]{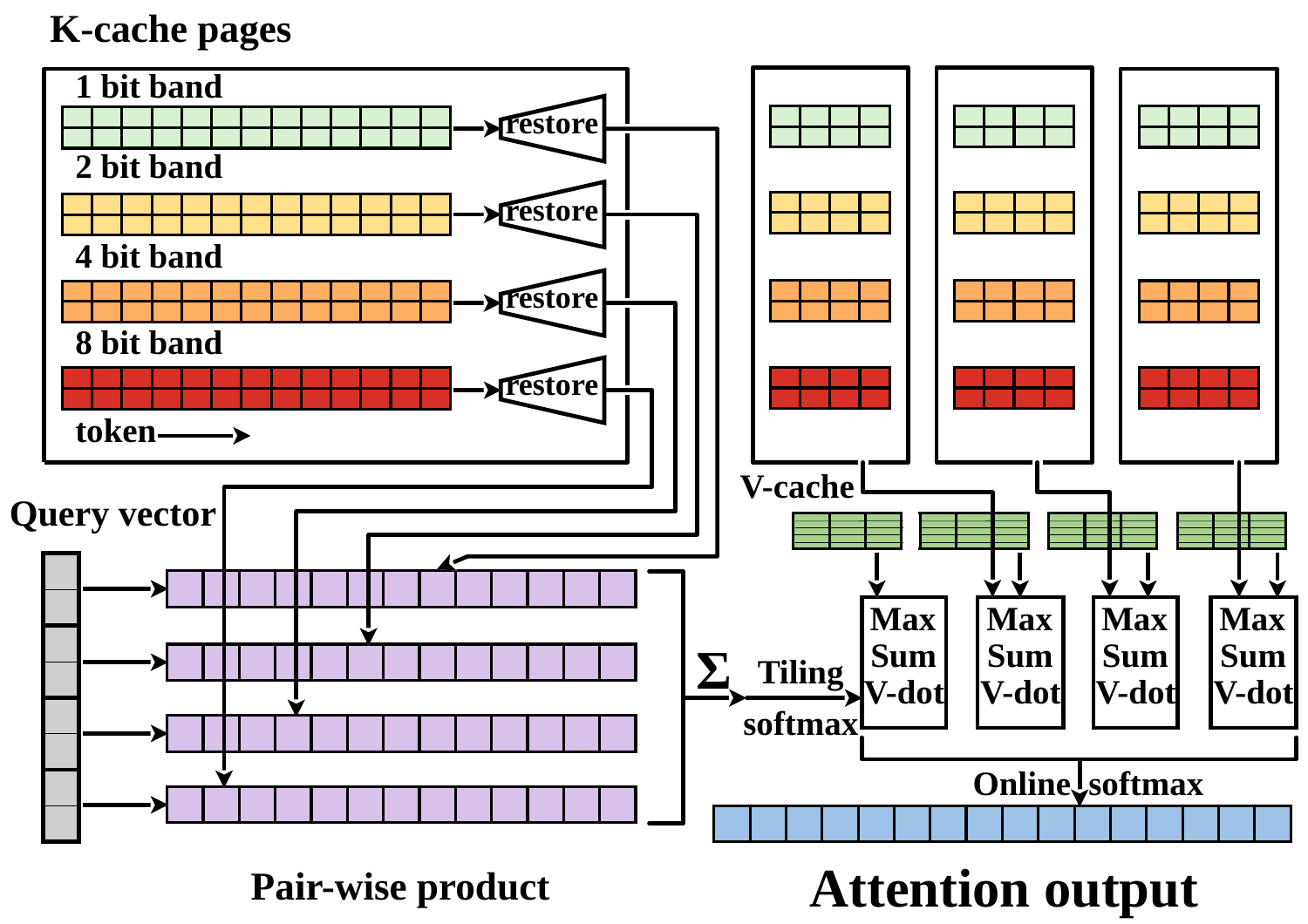}
\caption{\method{} decode organization. Pair-major bit bands feed page-local key reconstruction and score accumulation; token-major value pages produce partial attention outputs that are merged with dense regions.}
\label{fig:kernel-design}
\end{figure}

\subsection{Model-Wide Bit Allocation}

Given costs $E_{i,b}$, allocation chooses one width per pair under a model-wide label budget. For $M$ pairs and target average key width $B_{\mathrm{key}}\in[1.5,3.0]$, the budget is $2MB_{\mathrm{key}}$, rounded to the available $1/(2M)$ granularity. With $\mathcal W=\{1,2,4,8\}$, \method{} solves Eq.~\eqref{eq:model-wide-allocation}.
\begin{equation}
\label{eq:model-wide-allocation}
\begin{aligned}
    \min_{b_1,\ldots,b_M}\sum_{i=1}^{M}E_{i,b_i}
    \quad\text{s.t.}\quad
    b_i\in\mathcal W,\quad\sum_{i=1}^{M}b_i=2MB_{\mathrm{key}}.
\end{aligned}
\end{equation}
This multiple-choice knapsack \citep{sinha1979multiple} is solved exactly for the surrogate by dynamic programming over pairs and cumulative label cost, followed by backtracking. The technical appendices give details including the recurrence, complexity, and measured resources.

Figures~\ref{fig:mixed-precision-pairs} and~\ref{fig:layer-allocation} show representative calibrated pairs and the Qwen3-8B allocation by layer: 13.27\%, 19.27\%, 47.88\%, and 19.59\% of pairs use 1, 2, 4, and 8 bits.

\subsection{Pair-Major Cache and Fused Decoding}

\subsubsection{Cache Layout} Packing mixed-width key labels in the conventional \texttt{[batch, page, token, dimension]} order interleaves variable-width fields within each token. Locating a pair requires width-dependent bit offsets, and individual labels may cross byte boundaries. We therefore group key pairs into 1-, 2-, 4-, and 8-bit bands and store each band as \texttt{[batch, page, pair, packed token]}. Labels for each pair are contiguous along the token axis, with a uniform packing rule within each band. Value pages remain token-major, storing four INT2 labels per byte and one FP8 scale and zero point per group of $G_{\mathrm{value}}$ features. Each layer retains the first 32 attention-sink tokens \citep{xiao2024streamingllm} and a recent tail of at least 128 tokens in BF16, with the intervening history organized into 128-token quantized pages.

\subsubsection{Quantized Storage} To compress a page, keys are obtained pre-RoPE---directly during prefill or by inverse RoPE on a decode flush---and each pair is replaced by the index of its nearest learned codeword. Value groups are mapped to four affine levels, producing INT2 labels, scale, and zero points.

Prefill compresses complete pages between the prefix and tail, retaining an incomplete page densely. During decoding, when the tail reaches two pages, the older is compressed into history and the newer remains dense.

\subsubsection{Fused Decode} Figure~\ref{fig:kernel-design} details attention computation for one quantized page. The kernel scans the four key tensors, unpacks their labels, recovers pre-RoPE pair codewords, and reads the post-RoPE query in matching pairs. Each program processes the query heads sharing one KV head, reusing the same compressed key page across these heads. For each pair, it folds the cached position's RoPE rotation into the two-dimensional inner product and accumulates page scores. Fixed label widths and page-contiguous pair labels enable contiguous loads and avoid materializing a dense key page.

After computing the page scores, the kernel dequantizes the corresponding values and produces a page-local attention result. We use the standard online-softmax reduction \citep{milakov2018online} over the page partitioning of PagedAttention \citep{kwon2023pagedattention} to merge quantized pages with the dense prefix and tail into the attention output.

Algorithms~\ref{alg:offline-calibration} and~\ref{alg:runtime-cache} summarize the offline and runtime procedures. The technical appendices provide detailed error derivations and kernel implementation details.

\section{Experiments}

\begin{table}[t]
\centering
{%
\small
\renewcommand{\arraystretch}{1.30}
\tabcolsep=3.6pt
\begin{tabular}{
    c |
    l
    c |
    *{4}{S[table-format=2.2]}
    S[table-format=-2.2]
}
\toprule
 & {Method} & {BPE} & {32K} & {64K} & {128K} & {Avg.} & {Drop} \\
\midrule
\multirow{4}{*}{\rotatebox[origin=c]{90}{L3-8B}}
 & Original
 & 16.00 & 84.62
 & 82.15 & 75.02
 & 80.60 & 0.00 \\
 & KIVI & 3.00 & 72.62 & 68.30 & 65.14 & 68.69 & -11.91 \\
 & ChanMix & 3.09 & \bfseries 81.43 & \bfseries 80.64 & 69.54 & \bfseries 77.20 & \bfseries -3.40 \\
 & \cellcolor{gray!12}\method
 & \cellcolor{gray!12}\bfseries 2.13
 & \cellcolor{gray!12}80.98 & \cellcolor{gray!12}79.76
 & \cellcolor{gray!12}\bfseries 70.16 & \cellcolor{gray!12}76.97
 & \cellcolor{gray!12}-3.63 \\
\midrule
\multirow{4}{*}{\rotatebox[origin=c]{90}{Q3-8B}}
 & Original
 & 16.00 & 78.67
 & 69.49 & 66.32
 & 71.49 & 0.00 \\
 & Kitty & 2.41 & 74.16 & 62.72 & 59.51 & 65.46 & -6.03 \\
 & TurboQuant & 4.61 & 73.83 &\bfseries  66.94
 & 63.81 & 68.19 & -3.30 \\
 & \cellcolor{gray!12}\method
 & \cellcolor{gray!12}\bfseries 2.13
 & \cellcolor{gray!12}\bfseries 75.75 & \cellcolor{gray!12}65.31
 & \cellcolor{gray!12}\bfseries 64.15 & \cellcolor{gray!12}\bfseries 68.40
 & \cellcolor{gray!12}\bfseries -3.09 \\
\midrule
\multirow{3}{*}{\rotatebox[origin=c]{90}{Q3-14B}}
 & Original
 & 16.00 & 84.84
 & 79.98 & 75.61
 & 80.14 & 0.00 \\
 & Kitty & 2.41 & 80.12 & 73.63 & 66.36 & 73.37 & -6.77 \\
 & \cellcolor{gray!12}\method
 & \cellcolor{gray!12}\bfseries 2.13
 & \cellcolor{gray!12}\bfseries 83.05 & \cellcolor{gray!12}\bfseries 78.58
 & \cellcolor{gray!12}\bfseries 72.21 & \cellcolor{gray!12}\bfseries 77.95
 & \cellcolor{gray!12}\bfseries -2.19 \\
\bottomrule
\end{tabular}
}
\caption{RULER point estimates at long-context lengths. BPE is the asymptotic historical-region K/V rate; Drop is the signed change in average accuracy relative to BF16, so negative values indicate lower accuracy.}
\label{tab:ruler}
\end{table}

\begin{table}[t]
\centering
{%
\small
\renewcommand{\arraystretch}{1.30}
\tabcolsep=3.2pt
\begin{tabular}{
    c |
    l
    c |
    *{4}{S[table-format=2.2]}
    S[table-format=-2.2]
}
\toprule
 & {Method} & {BPE} & {AIME} & {LCB} & {GPQA} & {Avg.} & {Drop} \\
\midrule
\multirow{4}{*}{\rotatebox[origin=c]{90}{Q3-8B}}
 & Original
 & 16.00 & 61.11
 & 50.29 & 58.58
 & 56.66 & 0.00 \\
 & Kitty & 2.41 & \bfseries 63.33 & 44.57 & 54.55 & 54.15 & -2.51 \\
 & TurboQuant & 4.61 & 32.22 & 29.71 & 53.03 & 38.32 & -18.34 \\
 & \cellcolor{gray!12}\method
 & \cellcolor{gray!12}\bfseries 2.13
 & \cellcolor{gray!12}\bfseries 63.33 & \cellcolor{gray!12}\bfseries 46.29
 & \cellcolor{gray!12}\bfseries 58.08 & \cellcolor{gray!12}\bfseries 55.90
 & \cellcolor{gray!12}\bfseries -0.76 \\
\midrule
\multirow{3}{*}{\rotatebox[origin=c]{90}{Q3-14B}}
 & Original
 & 16.00 & 75.56
 & 56.57 & 64.64
 & 65.59 & 0.00 \\
 & Kitty & 2.41 & 66.67 & \bfseries 55.43 & 62.12 & 61.41 & -4.18 \\
 & \cellcolor{gray!12}\method
 & \cellcolor{gray!12}\bfseries 2.13
 & \cellcolor{gray!12}\bfseries 72.22 & \cellcolor{gray!12}54.02
 & \cellcolor{gray!12}\bfseries 64.14 & \cellcolor{gray!12}\bfseries 63.46
 & \cellcolor{gray!12}\bfseries -2.13 \\
\midrule
\multirow{4}{*}{\rotatebox[origin=c]{90}{DS-L3-8B}}
 & Original
 & 16.00 & 31.11
 & 32.00 & 50.00
 & 37.70 & 0.00 \\
 & KIVI & \bfseries 3.00 & 30.00 & 29.71 & 42.93 & 34.21 & -3.49 \\
 & ChanMix & 3.09 & 28.89 & 26.29 & 43.43 & 32.87 & -4.83 \\
 & \cellcolor{gray!12}\method$+$
 & \cellcolor{gray!12}\bfseries 3.00
 & \cellcolor{gray!12}\bfseries 31.11 & \cellcolor{gray!12}\bfseries 30.86
 & \cellcolor{gray!12}\bfseries 47.47 & \cellcolor{gray!12}\bfseries 36.48
 & \cellcolor{gray!12}\bfseries -1.22 \\
\bottomrule
\end{tabular}
}
\caption{Long-reasoning point estimates. AIME reports mean accuracy over three runs; Drop is the signed change in average accuracy relative to BF16. \method$+$ uses $(B_{\mathrm{key}},G_{\mathrm{value}})=(3.0,16)$, giving a 3.00-BPE historical-region rate.}
\label{tab:reasoning}
\end{table}

\subsection{Setup}

\subsubsection{Models and Calibration} We evaluate Qwen3-8B, Qwen3-14B \citep{qwen2025qwen3}, Llama3.1-8B \citep{meta2024llama3}, and a DeepSeek-R1 distilled Llama3.1-8B model \citep{deepseek2025r1}. Original and \method{} use BF16 weights from the same checkpoints; only cache representation and attention execution change. Original uses a BF16 KV cache with FlashAttention-2 (FA2) \citep{dao2024flashattention2}.

\subsubsection{Cache Rate} The primary $(B_{\mathrm{key}},G_{\mathrm{value}})=(2.0,64)$ configuration yields 2.125 BPE, reported as 2.13 BPE. Baselines are reproduced locally with aligned prompts and evaluators, retaining method-specific formats and released kernels where available. Reported BPE is the asymptotic historical-region rate including packed labels and quantization metadata; measured memory additionally includes dense regions, codebooks, page tables, and allocator padding. The compressed methods are evaluated using their default BPE configurations. Because distilled Llama lacks QK normalization and has wider calibrated Q/K ranges, \method$+$ uses $(B_{\mathrm{key}},G_{\mathrm{value}})=(3.0,16)$ (3.00 BPE) for the matched historical-rate comparison with KIVI.

\subsubsection{Quality Protocol} We evaluate RULER at 32K, 64K, and 128K using OpenCompass \citep{hsieh2024ruler,2023opencompass}; Qwen3 uses static YaRN scaling at 128K \citep{peng2024yarn}. We also evaluate AIME 2026 \citep{maa2026aime,dekoninck2026matharena}, LiveCodeBench v6 (LCB) \citep{jain2024livecodebench}, and GPQA-Diamond \citep{rein2024gpqa}. RULER stresses long input histories, whereas the remaining tasks probe generated reasoning trajectories. AIME and GPQA report accuracy, and LCB reports pass@1. All cache methods use identical prompts and generation settings for each benchmark. RULER uses greedy decoding; AIME, LCB, and GPQA use sampling with a temperature of 0.6, top-p of 0.95, top-k of 20, and a maximum generation length of 32,768 tokens.

\subsubsection{System Protocol} Runtime measurements use one NVIDIA A800 80GB PCIe GPU. Batch sweeps use 512 prompt and 512 decode tokens; context sweeps use batch 1 and 1,024 decode tokens. We report end-to-end time including cache construction and generation, together with peak and persistent memory. Further calibration, evaluation, rate-accounting, baseline, implementation, and measurement details are provided in the technical appendices. Each runtime configuration is evaluated in a fresh process and executed twice with the cache reinitialized between executions. The first execution absorbs kernel compilation, and we report the second. CUDA synchronization brackets the timed region, and peak GPU allocation statistics are reset before measurement.

\begin{figure*}[t]
\centering
\includegraphics[width=1.00\textwidth]{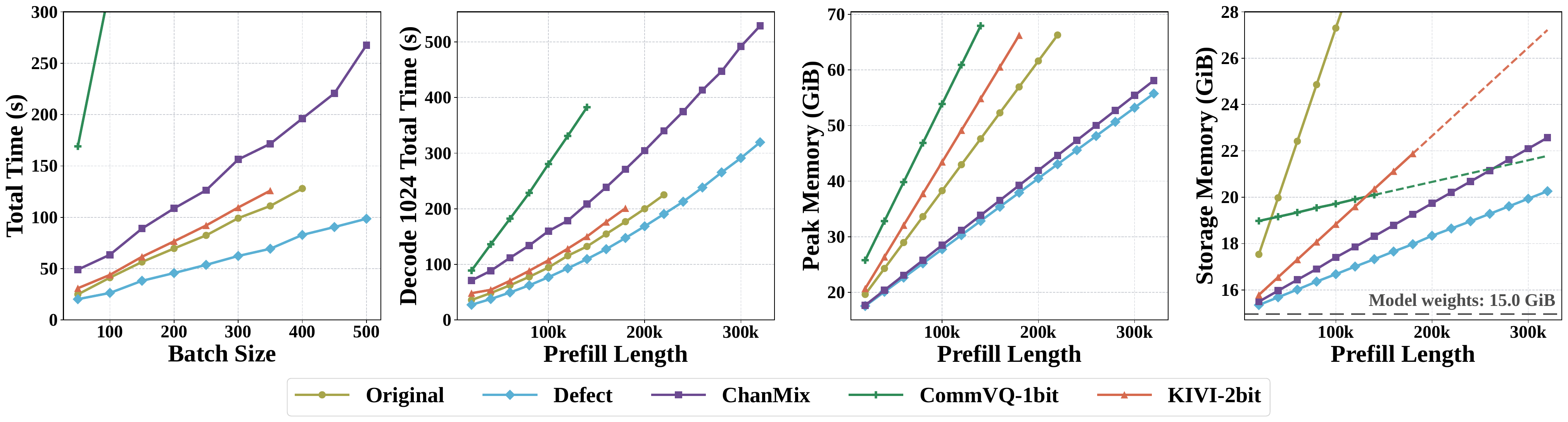}
\caption{End-to-end Llama3.1-8B runtime and memory on one A800. Batch sweeps use 512 prompt and 512 decode tokens; context sweeps use batch 1 and 1,024 decode tokens. Markers denote completed measurements, curves stop at the largest measured point, and storage projections use measured per-token footprints.}
\label{fig:runtime}
\end{figure*}

\subsection{Quality--Rate Trade-off}

At 2.13 BPE---the lowest rate in the main comparisons---\method{} limits mean RULER degradation relative to BF16 to 2.19--3.63 points while remaining competitive with higher-rate baselines (Table~\ref{tab:ruler}). At 128K, its scores are 4.64 and 5.85 points above Kitty on Qwen3-8B and Qwen3-14B, respectively. At higher cache rates than \method{}, ChanMix slightly leads the Llama3.1-8B average, and TurboQuant leads Qwen3-8B at 64K. These results indicate that \method{}'s main advantage is its favorable position on the Pareto frontier.

The same low-rate trade-off appears in generated reasoning on Qwen3. At 2.13 BPE, \method{} averages 55.90 and 63.46 on the 8B and 14B models, 0.76 and 2.13 points below BF16 (Table~\ref{tab:reasoning}). These averages are 1.75 and 2.05 points above Kitty, which operates at 2.41 BPE. For distilled Llama at the matched 3.00-BPE operating point, \method$+$ averages 36.48, 2.27 points above KIVI. The evidence therefore supports an aggregate quality--rate advantage.

\subsection{End-to-End Efficiency}

\subsubsection{Online Inference Efficiency} \method{} supports larger batches and longer contexts and reduces end-to-end latency at shared workloads. Figure~\ref{fig:runtime} reports runtime alongside peak memory and persistent post-generation storage. Peak memory includes transient activations and workspaces, and persistent storage comprises model weights and retained cache states. Together, these measurements quantify how KV-cache compression translates into storage savings, increased serving capacity, and faster inference.

In the batch sweep, \method{} reduces Llama3.1-8B time from 99.13 to 62.34 seconds at batch 300, a $1.59\times$ speedup, and also completes the batch-500 configuration. At the largest shared context length (220K), it reduces peak memory from 66.28 to 43.04 GiB and total time from 225.10 to 190.55 seconds, a $1.18\times$ speedup; persistent-storage measurements further show that \method{} uses less memory than the evaluated baselines, consistent with its lower cache rate.

\subsubsection{Offline Calibration Cost} Calibrating Qwen3-8B on 32,768 tokens takes 805.53 seconds (13.43 minutes) on one NVIDIA A800 80GB PCIe GPU, with peak GPU allocation of 15.86 GiB and peak CPU RSS of 6.45 GiB. The timing includes first-use Triton JIT compilation and excludes Python dependency imports. Codebook fitting accounts for 86.9\% of the total time; model-wide allocation and artifact serialization take 16.04 seconds. The resulting 44.60-MiB artifact is reused across prompts, tasks, and context lengths. Different target key rates reuse the fitted codebooks and error tables, requiring only a new allocation and assignment serialization. The technical appendices provide the detailed stage-level resource profile.

\subsection{Ablation Studies}

\subsubsection{Method Components and Allocation Objective}
Table~\ref{tab:method-ablation} compares key representations: Per-Token quantizes keys token-wise; Uniform/Learned 1D use uniformly spaced/learned scalar codebooks; Adjacent 2D groups neighboring coordinates, and RoPE pair groups the two coupled coordinates. Fixed uses uniform widths; Layer and Model optimize separate layer budgets and one global budget, respectively. Value formats specify group size and metadata precision. All configurations use $B_{\mathrm{key}}=2.0$ except the 2.25-BPE Per-Token diagnostic. Learned RoPE-pair codebooks with model-wide allocation achieve the strongest overall results.

Table~\ref{tab:allocation-objective-ablation} compares reconstruction MSE with query-energy-weighted MSE, holding codebooks, cache rate, and allocation scope fixed. Query weighting improves all three benchmarks, supporting query-sensitive precision allocation.

\begin{table}[!t]
\centering
{%
\small
\renewcommand{\arraystretch}{1.30}
\tabcolsep=3.8pt
\begin{tabular}{
    lll |
    *{3}{S[table-format=2.2]}
}
\toprule
K unit & Allocation & V format & {GPQA} & {LCB} & {RULER} \\
\midrule
Per-Token & Fixed & 128/BF16 & 0.00 & 0.00 & 1.54 \\
Uniform 1D & Model & 64/FP8 & 38.38 & 18.29 & 52.77 \\
Learned 1D & Model & 64/FP8 & 53.03 & 35.43 & 61.54 \\
Adjacent 2D & Model & 64/FP8 & 55.55 & 41.14 & 63.06 \\
RoPE pair & Fixed & 64/FP8 & 34.34 & 20.00 & 49.59 \\
RoPE pair & Layer & 64/FP8 & 55.55 & \bfseries 46.29 & 63.39 \\
RoPE pair & Model & 128/BF16 & 56.06 & 45.14 & 63.72 \\
\rowcolor{gray!12} RoPE pair & Model & 64/FP8 & \bfseries 58.08 & \bfseries 46.29 & \bfseries 64.15 \\
\bottomrule
\end{tabular}
}
\captionof{table}{Qwen3-8B method ablation; RULER uses 128K. All rows except Per-Token fix $B_{\mathrm{key}}=2.0$. The 64/FP8 and 128/BF16 value formats are rate matched but change both group size and metadata dtype.}
\label{tab:method-ablation}
\end{table}

\begin{table}[!t]
\centering
{%
\small
\renewcommand{\arraystretch}{1.30}
\tabcolsep=8.0pt
\begin{tabular}{
    l |
    *{3}{S[table-format=2.2,table-column-width=3.2em]}
}
\toprule
Allocation objective & {GPQA} & {LCB} & {RULER} \\
\midrule
MSE only & 54.55 & 38.85 & 62.37 \\
\rowcolor{gray!12} Query energy $\times$ MSE & \bfseries 58.08 & \bfseries 46.29 & \bfseries 64.15 \\
\bottomrule
\end{tabular}
}
\captionof{table}{Allocation-objective ablation at the primary Qwen3-8B configuration; only the allocation cost changes, and RULER uses 128K.}

\vspace{-10px}
\label{tab:allocation-objective-ablation}
\end{table}

\subsubsection{Calibration Sensitivity}
Table~\ref{tab:calibration-ablation} compares calibration corpora under the same token budget and cache configuration. Wikitext-2 provides competitive performance across reasoning tasks, supporting its use as a general-purpose corpus for cross-task reuse with a single offline calibration. Domain-specific corpora can further improve individual benchmarks through optional domain adaptation.

\begin{table}[t!]
\centering
{%
\small
\renewcommand{\arraystretch}{1.15}
\tabcolsep=2.8pt
\begin{tabular}{
    S[table-format=1.2,table-column-width=3.0em]
    S[table-format=3.0,table-column-width=3.0em]
    S[table-format=2.2,table-column-width=3.0em] |
    *{2}{S[table-format=2.2,table-column-width=3.2em]}
    S[table-format=2.2,table-column-width=3.5em]
    S[table-format=2.2,table-column-width=3.2em]
}
\toprule
{$B_{\mathrm{key}}$} & {$G_{\mathrm{value}}$} & {BPE} & {GPQA} & {LCB} & {RULER} & {Avg.} \\
\midrule
1.50 & 64 & 1.88 & 56.57 & 42.86 & 59.24 & 52.89 \\
1.75 & 64 & 2.00 & 56.06 & 45.14 & 63.02 & 54.74 \\
2.00 & 128 & 2.06 & 58.08 & 45.72 & 63.42 & 55.74 \\
\rowcolor{gray!12} 2.00 & 64 & 2.13 & 58.08 & 46.29 & 64.15 & 56.17 \\
2.25 & 64 & 2.25 & 58.58 & 46.86 & 64.02 & 56.49 \\
2.00 & 32 & 2.25 & 57.58 & 46.29 & 63.75 & 55.87 \\
2.50 & 64 & 2.38 & 58.08 & 46.29 & 64.51 & 56.29 \\
2.50 & 32 & 2.50 & 58.58 & 48.00 & 64.29 & 56.96 \\
2.50 & 16 & 2.75 & 58.58 & 48.00 & 64.96 & 57.18 \\
\rowcolor{gray!12} 3.00 & 16 & 3.00 & \bfseries 59.09 & \bfseries 49.71 & \bfseries 65.18 & \bfseries 57.99 \\
\multicolumn{2}{c}{BF16} & 16.00 & 58.58 & 50.29 & 66.32 & 58.40 \\
\bottomrule
\end{tabular}
}
\caption{Qwen3-8B cache-rate ablation. Avg. is the arithmetic mean of GPQA, LCB, and 128K RULER; the 16.00-BPE row is the BF16 full-precision cache.}
\label{tab:cache-ablation-rate}
\end{table}

\begin{table}[!t]
\centering
{%
\small
\renewcommand{\arraystretch}{1.15}
\tabcolsep=5.0pt
\begin{tabular}{l | *{4}{S[table-format=2.2,table-column-width=2.8em]}}
\toprule
Calibration mix & {AIME} & {LCB} & {GPQA} & {Avg.} \\
\midrule
\rowcolor{gray!12} $16\times$ Wikitext-2 & 63.33 & 46.29 & 58.08 & 55.90 \\
$5\times$ Code + $11\times$ Math & \bfseries 64.44 & 45.71 & 56.06 & 55.40 \\
$8\times$ Math + $8\times$ Science & 60.00 & 48.57 & \bfseries 61.11 & \bfseries 56.56 \\
$16\times$ Math & \bfseries 64.44 & \bfseries 49.14 & 54.04 & 55.87 \\
$16\times$ Chat & 62.22 & 46.29 & 57.58 & 55.36 \\
\bottomrule
\end{tabular}
}
\captionof{table}{Qwen3-8B calibration-corpus ablation. Avg. is the arithmetic mean of AIME, LCB, and GPQA.}
\label{tab:calibration-ablation}
\end{table}

\subsubsection{Surrogate and Horizon Validation}
Across 40 Qwen3-8B assignments sharing codebooks and a 2.13-BPE budget, the calibration surrogate and complete held-out score error have Spearman correlation $\rho=0.9931$. For the primary assignment, omitting cross-pair terms gives aggregate error 3.9942 versus 4.0746 for the full objective, a $-1.97\%$ relative difference. Across RoPE-averaging horizons (Table~\ref{tab:rope-error-ablation}), GPQA and 128K RULER change by at most 0.51 and 0.39 points relative to the long-window limit. These results support the surrogate's use for budget-constrained allocation and the downstream stability of the long-window setting.

\subsubsection{Dense-Buffer Sensitivity}
Table~\ref{tab:cache-ablation-fixed-rate} reports the effect of varying BF16 sink and recent buffers at a fixed 2.13-BPE historical-cache rate. Retaining 32 sink and 128 recent tokens improves GPQA and LCB by 2.52 and 2.87 points. Expanding these buffers to 64 and 256 tokens yields further gains at the cost of additional BF16 storage. The default of 32 sink and 128 recent tokens captures most of the observed improvement while limiting BF16 storage overhead.

\begin{figure}[htbp]
\centering
\includegraphics[width=\columnwidth]{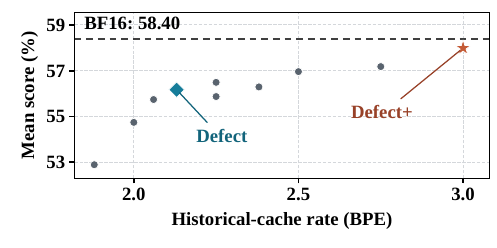}
\caption{Qwen3-8B mean GPQA, LCB, and RULER-128K score across cache rates. See Table \ref{tab:cache-ablation-rate} for specific results.}
\label{fig:quality-rate-compact}
\end{figure}

\subsubsection{Key and Value Rate Parameters} The Qwen3-8B cache-rate ablation sweep varies $B_{\mathrm{key}}$ and $G_{\mathrm{value}}$ to examine the rate--quality trade-off. As shown in Figure~\ref{fig:quality-rate-compact}, the average score across benchmarks generally improves with increasing cache rate, with smaller gains beyond 2.13 BPE. This trend supports 2.13 BPE as the recommended default for \method{}. The 3.00-BPE \method$+$ configuration further narrows the performance gap to the BF16 reference. Overall, \method{} offers a favorable, flexibly configurable rate--quality frontier.

\begin{table}[!t]
\centering
{%
\small
\renewcommand{\arraystretch}{1.15}
\tabcolsep=8.0pt
\begin{tabular}{
    l |
    *{2}{S[table-format=2.2,table-column-width=4.0em]}
}
\toprule
Horizon & {GPQA} & {RULER} \\
\midrule
\rowcolor{gray!12} Inf. & 58.08 & \bfseries 64.15 \\
128K & 58.08 & 63.92 \\
16K & \bfseries 58.59 & 64.07 \\
1 & 57.58 & 63.76 \\
\bottomrule
\end{tabular}
}
\caption{Qwen3-8B point estimates under different RoPE-averaging horizons. Inf. denotes the long-window limit used by the primary assignment; RULER is evaluated at 128K.}
\label{tab:rope-error-ablation}
\end{table}

\begin{table}[!t]
\centering
{%
\small
\renewcommand{\arraystretch}{1.15}
\tabcolsep=5.0pt
\begin{tabular}{
    *{2}{S[table-format=3.0,table-column-width=3.5em]} |
    *{2}{S[table-format=2.2,table-column-width=4.0em]}
}
\toprule
{Sink} & {Recent} & {GPQA} & {LCB} \\
\midrule
0 & 0 & 55.56 & 43.42 \\
0 & 128 & 58.08 & 45.14 \\
32 & 64 & 57.58 & 46.29 \\
\rowcolor{gray!12} 32 & 128 & 58.08 & 46.29 \\
64 & 256 & \bfseries 58.59 & \bfseries 46.85 \\
\bottomrule
\end{tabular}
}
\caption{Qwen3-8B dense-buffer sensitivity at the 2.13-BPE historical-region rate. Sink and Recent are fixed BF16 retention counts; the shaded row is deployed.}

\label{tab:cache-ablation-fixed-rate}
\end{table}

\section{Conclusion}

We presented \method{}, a KV-cache design that allocates precision using query-weighted codebook distortion at RoPE-pair granularity. Using the same pair unit for model-wide allocation, cache layout, and fused decoding connects attention-level sensitivity to an executable compressed representation. Across the evaluated long-context and reasoning tasks, the primary 2.13-BPE configuration remains competitive with higher-rate compressed baselines. In the reported A800 workload, \method{} reduces measured KV-cache storage by $7.33\times$ relative to BF16; across the runtime sweeps, it expands the feasible batch and context ranges and delivers up to a $1.59\times$ end-to-end speedup. These results suggest that inference compression benefits from co-designing its sensitivity metric, quantization unit, and execution layout.

\clearpage

\section{Acknowledgements}

This work was supported by the Xiaomi Open-Competition Research Program, the CIPS-SMP-Zhipu Large Model Fund, and the Technology Innovation Program of Hubei Province (No.~2024BAB043).

The first and second authors of this paper are both undergraduate students from Lei Jun Class, Wuhan University. We thank Mr. Lei Jun for his support of the educational endeavors of Wuhan University.

The name \method{} is from a role in \textit{Slay the Spire}. We thank MegaCrit, especially Mr. Anthony Giovannetti, for the wonderful game.

\bibliography{Defect}

\clearpage
\appendix
\setcounter{secnumdepth}{1}
\setcounter{section}{0}
\setcounter{figure}{0}
\setcounter{table}{0}
\setcounter{equation}{0}
\renewcommand{\thesection}{\Alph{section}}
\renewcommand{\thefigure}{A\arabic{figure}}
\renewcommand{\thetable}{A\arabic{table}}
\renewcommand{\theequation}{A\arabic{equation}}
\raggedbottom
\section*{Technical Appendices}
\section*{Guide to These Appendices}
Implementation and experiment resources are available at \url{https://github.com/Shyanko/DefectQuant}.
Section~\ref{app:sec:theory} derives the query-weighted surrogate and exact allocation solver.
Section~\ref{app:sec:runtime} details the deployed cache and fused decoder.
Section~\ref{app:sec:calibration} records calibration settings, resource measurements, and scaling.
Sections~\ref{app:sec:surrogate} and~\ref{app:sec:diagnostics} provide the underlying surrogate and cache diagnostics.
Section~\ref{app:sec:ablations} specifies the component ablations and evaluates allocation under tight key budgets.
Sections~\ref{app:sec:blockgtq} and~\ref{app:sec:infinitebench} report baseline quality comparisons and complementary long-document results.
Section~\ref{app:sec:protocol} records evaluation protocols, baseline formats, and software versions.
Tables, figures, and equations use an A prefix; section letters identify the appendices.

\section{Theoretical Details}
\label{app:sec:theory}

\subsection{Derivation of the Query-Weighted Allocation Surrogate}

Fix one layer and one KV head, let $h\in\mathcal G$ index the query heads that share it, and let $i$ index its two-dimensional RoPE pairs. We suppress the fixed layer and KV-head indices below. For query position $t$ and cached-key position $j$, the pair contribution and complete score for query head $h$ are
\begin{equation}
\label{app:eq:supp-pair-score}
 s_{tj,h,i}=q_{t,h,i}^{\top}R_{j-t,i}k_{j,i},
 \qquad
 s_{tj,h}=D^{-1/2}\sum_i s_{tj,h,i}.
\end{equation}
For the local widths induced by a model-wide assignment $\mathbf b$, let $\hat k_{j,i,b_i}$ be the nearest codeword at width $b_i$ and define the residual $\delta k_{j,i,b_i}=k_{j,i}-\hat k_{j,i,b_i}$. RoPE orthogonality gives the exact score error
\begin{equation}
\label{app:eq:supp-score-error}
\begin{aligned}
\Delta s_{tj,h}(\mathbf b)
&\equiv s_{tj,h}-\hat s_{tj,h}(\mathbf b)\\
&=D^{-1/2}\sum_i q_{t,h,i}^{\top}R_{j-t,i}\delta k_{j,i,b_i}.
\end{aligned}
\end{equation}

The local calibration objective sums the expected squared pre-softmax score error over all query heads that consume this KV head; the model-wide objective sums the same quantity over layers and KV heads:
\begin{equation}
\label{app:eq:supp-full-objective}
\mathcal J_{\mathrm{full}}(\mathbf b)
 =\mathbb E\!\left[\sum_{h\in\mathcal G}\Delta s_{tj,h}(\mathbf b)^2\right].
\end{equation}
Define $z_{h,i,b_i}=q_{t,h,i}^{\top}R_{j-t,i}\delta k_{j,i,b_i}$. Expanding the square in Eq.~\eqref{app:eq:supp-full-objective} gives the exact decomposition
\begin{equation}
\label{app:eq:supp-cross-decomposition}
\begin{aligned}
\mathcal J_{\mathrm{full}}(\mathbf b)
&=D^{-1}\Biggl\{
 \sum_i\mathbb E\!\left[\sum_{h\in\mathcal G}z_{h,i,b_i}^2\right]\\
&\qquad+\sum_{i\ne m}\mathbb E\!\left[
 \sum_{h\in\mathcal G}z_{h,i,b_i}z_{h,m,b_m}\right]\Biggr\}.
\end{aligned}
\end{equation}
The first sum is pair additive; the second contains cross-pair covariance and prevents independent per-pair costs. The calibration objective uses the additive surrogate
\begin{equation}
\label{app:eq:supp-additive-objective}
\mathcal J_{\mathrm{add}}(\mathbf b)
 \equiv D^{-1}\sum_i A_{i,b_i},
 \qquad
 A_{i,b}\equiv\mathbb E\!\left[\sum_{h\in\mathcal G}z_{h,i,b}^2\right],
\end{equation}
which approximates Eq.~\eqref{app:eq:supp-full-objective} by omitting the cross-pair covariance terms.

To form the factorized pair cost from separately collected query and key residual statistics, let $\mathcal G(i)$ be the query heads sharing the KV head of pair $i$ and define their summed query second moment and the residual second moment by
\begin{equation}
\label{app:eq:supp-second-moments}
 Q_i\equiv\mathbb E\!\left[\sum_{h\in\mathcal G(i)}q_{h,i}q_{h,i}^{\top}\right],
 \qquad
 S_{i,b}\equiv\mathbb E\!\left[\delta k_{i,b}\delta k_{i,b}^{\top}\right].
\end{equation}
At relative offset $r=t-j$, the exact pair cost and its product-of-moments approximation are
\begin{equation}
\label{app:eq:supp-offset-cost}
\begin{aligned}
\varepsilon_{i,b}(r)
&\equiv\mathbb E\!\left[\sum_{h\in\mathcal G(i)}
 \bigl(q_{h,i}^{\top}R_{-r,i}\delta k_{i,b}\bigr)^2\right]\\
&\approx\widetilde\varepsilon_{i,b}(r)
\equiv\operatorname{tr}\!\left(R_{-r,i}^{\top}Q_iR_{-r,i}S_{i,b}\right).
\end{aligned}
\end{equation}
Calibration estimates $Q_i$ and $S_{i,b}$ separately.

For a two-dimensional rotation angle $\theta$, averaging over one full RoPE phase gives the exact isotropic identity
\begin{equation}
\label{app:eq:supp-phase-identity}
 \frac{1}{2\pi}\int_0^{2\pi}R_{\theta}^{\top}Q_iR_{\theta}\,d\theta
 =\frac{\operatorname{tr}(Q_i)}{2}I_2.
\end{equation}
Let $q_i\equiv\operatorname{tr}(Q_i)$ be the aggregate query energy and $e_{i,b}\equiv\operatorname{tr}(S_{i,b})$ be the pair codebook MSE defined by the pair-codebook objective in the main paper. Applying Eq.~\eqref{app:eq:supp-phase-identity} to the factorized cost in Eq.~\eqref{app:eq:supp-offset-cost} yields
\begin{equation}
\label{app:eq:supp-phase-cost}
 E_{i,b}^{(\infty)}
 \equiv\frac{1}{2\pi}\int_0^{2\pi}\widetilde\varepsilon_{i,b}(\theta)\,d\theta
 =\frac{1}{2}\,q_i e_{i,b}.
\end{equation}
The factor $q_i$ weights the codebook MSE by each pair's aggregate query energy.

For a finite causal window of length $L$, relative offset $r$ appears $L-r$ times among the $L(L+1)/2$ query--key pairs. The corresponding finite-window cost is
\begin{equation}
\label{app:eq:supp-finite-window-cost}
 E_{i,b}^{(L)}
 =\sum_{r=0}^{L-1}\frac{2(L-r)}{L(L+1)}\widetilde\varepsilon_{i,b}(r).
\end{equation}

Let $\omega_i$ be pair $i$'s RoPE angular frequency. Conjugating a symmetric $2\times2$ matrix by $R_{-r,i}$ gives
\begin{equation}
\label{app:eq:supp-infinite-cost}
\begin{aligned}
\widetilde\varepsilon_{i,b}(r)
&=a_0+a_c\cos(2r\omega_i)+a_s\sin(2r\omega_i),\\
a_0&=\frac{1}{2}q_i e_{i,b}.
\end{aligned}
\end{equation}
For $z=e^{2\mathrm{i}\omega_i}\ne1$, the normalized triangular average of either nonconstant harmonic satisfies
\begin{equation}
\label{app:eq:supp-triangular-limit}
\begin{aligned}
\frac{2}{L(L+1)}\sum_{r=0}^{L-1}(L-r)z^r
&=\frac{2[L-(L+1)z+z^{L+1}]}{L(L+1)(1-z)^2}\\
&\longrightarrow0.
\end{aligned}
\end{equation}
The evaluated RoPE schedules have $\omega_i\notin\pi\mathbb Z$, so Eq.~\eqref{app:eq:supp-triangular-limit} removes both harmonics and $\lim_{L\to\infty}E_{i,b}^{(L)}=a_0=E_{i,b}^{(\infty)}$. Phase averaging is the long-window limit of the factorized pair cost; finite windows can differ from that limit. Equations~\eqref{app:eq:supp-cross-decomposition} and~\eqref{app:eq:supp-offset-cost} contain the two calibration approximations: omitted cross-pair terms and factorized query/residual~moments.

\subsection{Exact Dynamic-Programming Allocation}

Given the long-window costs $E_{i,b}^{(\infty)}$, selecting one width for each pair is a multiple-choice knapsack problem \citep{sinha1979multiple}. For $M$ pairs and a target average key width $B_{\mathrm{key}}$ bits per scalar, the total label budget is $K=2MB_{\mathrm{key}}$ bits because each label represents two key scalars. After rounding $K$ to an attainable integer budget, the allocator~solves
\begin{equation}
\label{app:eq:supp-allocation-objective}
\begin{aligned}
 \min_{b_1,\ldots,b_M}\quad&\sum_{i=1}^{M}E_{i,b_i}^{(\infty)}\\
 \text{s.t.}\quad&b_i\in\{1,2,4,8\},\qquad
 \sum_{i=1}^{M}b_i=K.
\end{aligned}
\end{equation}
The common factor $D^{-1}$ does not affect the minimizing assignment. Define the extra cost $d_b=b-1\in\{0,1,3,7\}$ and the extra-bit budget $C=K-M$. Let $F_i(c)$ be the minimum surrogate cost for the first $i$ pairs using exactly $c$ extra bits. The boundary conditions are $F_0(0)=0$ and $F_0(c>0)=+\infty$. With $\mathcal W=\{1,2,4,8\}$, the recurrence is
\begin{equation}
\label{app:eq:supp-allocation-dp}
F_i(c)=\min_{\substack{b\in\mathcal W\\d_b\leq c}}
\left\{F_{i-1}(c-d_b)+E_{i,b}^{(\infty)}\right\}.
\end{equation}
Unreachable states remain at $+\infty$, so the same recurrence handles every supported target budget. For each finite state, the implementation stores the minimizing candidate index in a uint8 backpointer. Let $P_i(c)$ denote the corresponding width after indexing $\mathcal W$. Starting from $c_M=C$, backtracking sets $b_i=P_i(c_i)$ and $c_{i-1}=c_i-(b_i-1)$ until all pairs are assigned. This returns the exact minimizer of Eq.~\eqref{app:eq:supp-allocation-objective} for the fitted surrogate costs.

The cost frontier uses two FP64 arrays of length $C+1$, while the backpointers use $M(C+1)$ bytes. The solver requires $O(C)$ working memory, $O(MC)$ recovery memory, and $O(MC|\mathcal W|)$ time. For $\mathcal W=\{1,2,4,8\}$, counting only valid candidate--state transitions gives $M(4C-7)$ relaxations when $C\geq7$.

\section{Runtime Kernel Implementation}
\label{app:sec:runtime}

The evaluated runtime uses PyTorch for cache orchestration and Triton kernels for page conversion and single-token decode attention \citep{tillet2019triton}. It replaces the Qwen3 and Llama self-attention forward methods at the attention boundary while retaining the model's projection, normalization, rotary-embedding, and output-projection modules. For Qwen3, Q/K normalization is therefore applied before either tensor enters the cache path. The initial prompt uses the model's configured dense attention implementation; after that attention call returns, the cache is converted to the deployed representation. All subsequent one-token decoding steps attend directly over that representation.

\subsection{Cache Layout and Page Lifecycle}

Let $T_p=128$ be the page size, $R=128$ the target recent-region length, and $M_b$ the number of RoPE pairs in one layer assigned width $b$. The assignment is partitioned into four head-major bands for $b\in\{1,2,4,8\}$. K labels are packed along the token dimension, while pages and pair sites remain~explicit:
\begin{equation}
\mathcal L_b:\ [B,P,M_b,T_p b/8]\ \mathrm{uint8}.
\end{equation}
Thus, one byte stores $8/b$ consecutive labels for the same pair; 8-bit labels use one byte each. The artifact loader preserves the original KV-head-major pair ordering and records one start offset and pair count per KV head in every band, so a decode program visits only the pairs belonging to its KV~head.

V uses affine int2 groups of $G$ features. Its page tensors are
\begin{equation}
\begin{aligned}
\mathcal L_V&:\ [B,H_{\mathrm{KV}},P,T_p,D/4]\ \mathrm{uint8},\\
\mathcal S_V,\mathcal Z_V&:\ [B,H_{\mathrm{KV}},P,T_p,D/G]\ \mathrm{FP8}.
\end{aligned}
\end{equation}
Four adjacent int2 labels are stored in each byte. In addition to the quantized pages, each layer retains the first 32 post-RoPE K tokens and their V tokens as a dense BF16 sink. The recent post-RoPE K and V tensors occupy fixed slabs of capacity $R+T_p$. Their valid length grows during decoding; when it reaches $R+T_p$, the oldest complete page is quantized and the remaining $R$ tokens are shifted to the front. This keeps the persistent recent region fixed while providing one page of staging space without reallocating the tail at every token.

\begin{figure*}[t]
\centering
\includegraphics[width=0.98\textwidth]{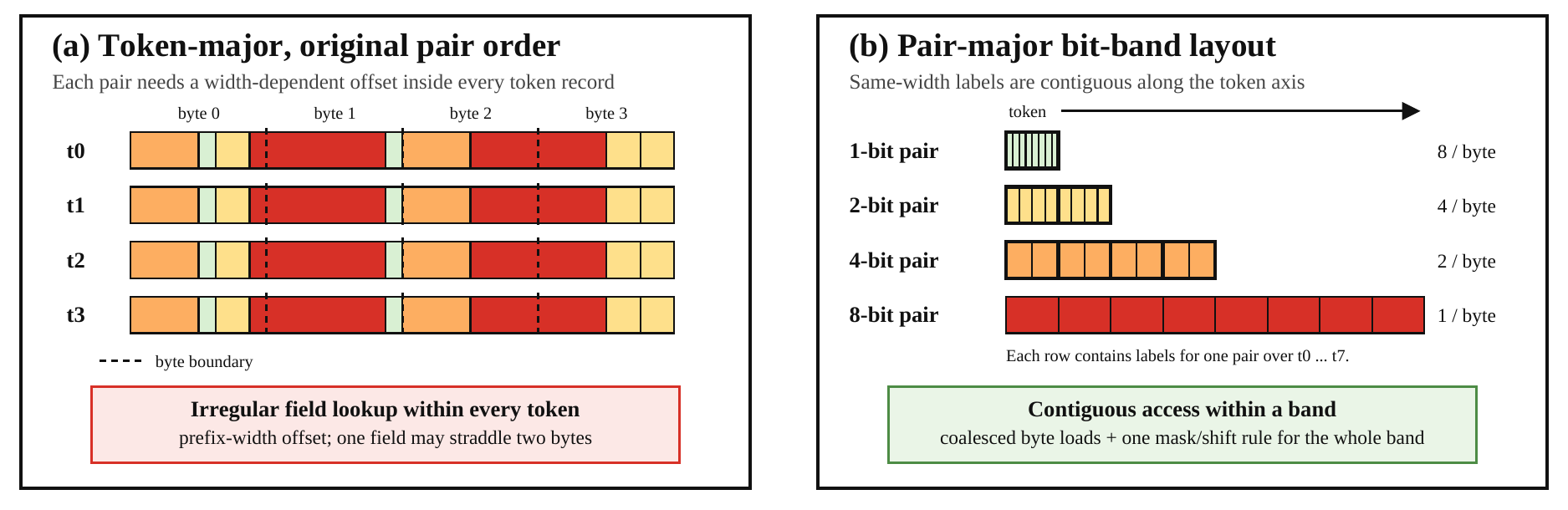}
\caption{Why the deployed K-cache layout is pair-major. (a) Keeping the original pair order interleaves 1-, 2-, 4-, and 8-bit fields inside each token record. Locating pair $i$ in token $t$ requires the record base and a prefix sum over preceding pair widths; because the resulting offset need not be byte aligned, one field can straddle two bytes. (b) Grouping labels first by width and then by pair makes labels consecutive along the token axis. A $b$-bit band packs $8/b$ labels per byte and is consumed with contiguous loads and a band-wide mask/shift rule.}
\label{app:fig:pair-major-layout}
\end{figure*}

Figure~\ref{app:fig:pair-major-layout} illustrates why K labels are transposed before packing. In a token-major layout that preserves the original pair order, fixed 1-, 2-, 4-, and 8-bit fields remain irregularly interleaved inside every token record. Locating the field for pair $i$ in token $t$ therefore requires the token-record base plus the prefix sum of all preceding pair widths. That offset is not generally byte aligned, so the field can straddle two bytes. Pair-major bands instead make the token axis contiguous for each pair. Every $b$-bit band can then use one shared unpack rule and store exactly $8/b$ consecutive token labels per byte.

\subsection{Page Quantization and Packing}

For K, \texttt{assign\_labels\_block\_kernel} launches a three-dimensional grid over batch items, pair sites within one bit band, and token blocks. One program loads the two coordinates of one pair for up to 256 tokens, scans that pair's $2^b$ centers in FP32, and writes
\begin{equation}
\ell_{t,i}^{(b)}=\arg\min_{0\leq c<2^b}
\left\lVert k_{t,i}-C_{i,b,c}\right\rVert_2^2.
\end{equation}
This organization avoids materializing a token-by-center distance tensor. A second kernel, \texttt{pack\_labels\_kernel}, packs the resulting uint8 labels into exact 1-, 2-, or 4-bit storage along each page's token axis; the 8-bit band only requires a view and permutation. Empty bands remain zero-width tensors, allowing every layer to expose the same four-band~interface.

For V, \texttt{quantize\_value\_int2\_kernel} assigns one program to each batch, KV-head, and token tuple. The program loads the complete $D$-dimensional V vector, reshapes it into groups, and computes for each group
\begin{equation}
\begin{aligned}
z&=\min_j v_j,\qquad
s=\max\!\left(\frac{\max_j v_j-z}{3},10^{-6}\right),\\
\ell_j&=\operatorname{clip}\!\left(
\left\lfloor\frac{v_j-z}{s}+\frac12\right\rfloor,0,3\right).
\end{aligned}
\end{equation}
Label selection and packing are performed in one launch. The extrema and scale are computed in FP32, and $s$ and $z$ are cast to FP8 E4M3FNUZ only after the labels have been selected, matching the value-metadata diagnostic above.

Prefill exposes pre-RoPE K directly, so its historical pages can be assigned to codebooks after dense attention. During decode, \texttt{append\_rope\_token\_kernel} fuses Q/K rotary embedding with the writes of the new post-RoPE K and V rows into the fixed recent slabs. When a K page leaves that slab, \texttt{inverse\_rope\_kernel} removes the page's position-dependent rotation once, after which the recovered pre-RoPE page is assigned and packed using the same codebooks. The inverse kernel includes the model's rotary attention-scaling factor and uses the absolute page offset, so prefill-created and decode-created pages share one historical layout.

\subsection{Fused Packed Decode Attention}

Decode is split into block-local accumulation and a global softmax merge. Both the quantized-history and dense-region stage-1 kernels use 128-token blocks. For each batch item, KV head, and token block, a program processes all GQA query heads sharing that KV head and emits, for each \mbox{query head},
\begin{equation}
\begin{aligned}
m_n&=\max_{t\in n}s_t,\qquad
d_n=\sum_{t\in n}e^{s_t-m_n},\\
\mathbf o_n&=\sum_{t\in n}e^{s_t-m_n}\mathbf v_t.
\end{aligned}
\end{equation}
Scores, maxima, denominators, and partial output vectors are accumulated in FP32.

For historical pages, \path{quant_pages_stage1_kernel} does not reconstruct a dense K tensor. It unpacks labels for the 1-, 2-, 4-, and 8-bit bands, selects their two-dimensional centers, and immediately accumulates each pair's score contribution. The cached K centers are pre-RoPE; for every historical token position, the kernel folds the corresponding rotary angle into coefficients derived from the post-RoPE query. It therefore evaluates the same rotated dot product without writing rotated historical keys. The 1-, 2-, and 4-bit center selections are statically unrolled, while the 8-bit band uses indexed center loads.

The same historical-page program consumes V. It unpacks four int2 labels per byte, expands the per-token group scale and zero point, reconstructs a small V tile, and immediately multiplies that tile by the block-local softmax probabilities. The deployed FP8 path reads E4M3FNUZ metadata as raw bytes and expands it to FP32 inside Triton, avoiding a separate converted metadata tensor. BF16 or FP16 matrix operands are used for the probability--value dot products according to the model dtype, with FP32 accumulation.

Dense sink and recent tokens are handled by \texttt{segmented\_dense\_stage1\_kernel}. The kernel treats the two physical slabs as one logical dense segment through masked addressing, rather than concatenating them for every layer and decoding step. A cache-level validity mask is applied in both dense and quantized kernels, preserving batched padding semantics.

Finally, \texttt{split\_decode\_stage2\_kernel} launches one program per batch item and query head. It merges the block-local triples with a numerically stable log-sum-exp recurrence. With $m=\max_n m_n$, the returned attention vector is
\begin{equation}
\mathbf y=
\frac{\sum_n e^{m_n-m}\mathbf o_n}
{\sum_n e^{m_n-m}d_n}.
\end{equation}
The merge visits block statistics in chunks of 128 and writes the single-token output in the model dtype. No full historical K/V reconstruction or sequence-length attention matrix is~allocated.

\subsection{Launch Specialization and Runtime Integration}

The Triton launches specialize the head dimension, page size, value-group size, GQA group size, label width, and model dtype as compile-time constants. One quantized stage-1 program owns a complete $(\mathrm{batch},\mathrm{KV\ head},\mathrm{token\ block})$ output tile, so the implementation requires no atomics. The temporary FP32 accumulators, maxima, and denominators are allocated once at cache level, enlarged only when the required block count grows, and reused across transformer~layers.

The Qwen3 and Llama wrappers share the same cache and decode kernels. Model-specific code remains limited to their native Q/K projections and normalization and to the corresponding rotary-embedding helper. After the stage-2 merge, the result returns to the unmodified model output projection. Page migration occurs after the current token's attention has completed, ensuring that the newly appended token participates in that step through the dense recent path and moves to packed history only after it ages beyond the retained region.

\section{Calibration Resources and Scaling}
\label{app:sec:calibration}

\subsection{Calibration Stages and Settings}

\begin{table*}[t]
\centering
{%
\small
\renewcommand{\arraystretch}{1.18}
\tabcolsep=4.0pt
\begin{tabular}{@{}p{0.38\textwidth} c c c c@{}}
\toprule
Calibration stage
& \shortstack{Wall time\\(s)}
& \shortstack{Peak GPU\\(GiB)}
& \shortstack{Peak CPU RSS\\(GiB)}
& \shortstack{Peak temporary\\storage (GiB)} \\
\midrule
Model loading and calibration-window preparation & 20.76 & 15.26 & 4.59 & $<0.01$ \\
Pre-RoPE key capture and query statistics & 59.32 & 15.86 & 6.45 & 4.50 \\
1-bit codebook fitting & 120.35 & 0.70 & 1.95 & 4.54 \\
2-bit codebook fitting & 48.16 & 0.77 & 1.89 & 4.54 \\
4-bit codebook fitting & 66.71 & 0.77 & 1.89 & 4.54 \\
8-bit codebook fitting & 465.02 & 0.79 & 1.89 & 4.54 \\
Model-wide DP and artifact serialization & 16.04 & $<0.01$ & 2.02 & 4.54 \\
End-to-end calibration & 805.53 & 15.86 & 6.45 & 4.54 \\
\bottomrule
\end{tabular}
}
\caption{Stage-level time and space profile for Qwen3-8B calibration.}
\label{app:tab:calibration-stage-profile}
\end{table*}

\begin{table*}[t]
\centering
{%
\small
\renewcommand{\arraystretch}{1.16}
\tabcolsep=4.2pt
\begin{tabular}{@{}l
    S[table-format=2.0]
    S[table-format=1.0]
    S[table-format=5.0]
    S[table-format=3.2]
    S[table-format=2.2]
    S[table-format=1.2]@{}}
\toprule
Model & {Layers} & {$H_{\mathrm{KV}}$} & {RoPE-pair sites} & {K-means distances (T)} & {DP relaxations (G)} & {DP predecessor (GiB)} \\
\midrule
Qwen3-0.6B       & 28 & 8 & 14336 & 56.77  & 2.47  & 0.57 \\
Qwen3-1.7B       & 28 & 8 & 14336 & 56.77  & 2.47  & 0.57 \\
Qwen3-4B         & 36 & 8 & 18432 & 72.99  & 4.08  & 0.95 \\
Qwen3-8B         & 36 & 8 & 18432 & 72.99  & 4.08  & 0.95 \\
Qwen3-14B        & 40 & 8 & 20480 & 81.10  & 5.03  & 1.17 \\
Qwen3-30B-A3B    & 48 & 4 & 12288 & 48.66  & 1.81  & 0.42 \\
Qwen3-32B        & 64 & 8 & 32768 & 129.76 & 12.88 & 3.00 \\
Qwen3-235B-A22B  & 94 & 4 & 24064 & 95.29  & 6.95  & 1.62 \\
Llama3.1-8B      & 32 & 8 & 16384 & 64.88  & 3.22  & 0.75 \\
DeepSeek-R1-Distill-Llama-8B & 32 & 8 & 16384 & 64.88 & 3.22 & 0.75 \\
\bottomrule
\end{tabular}
}
\caption{Theoretical calibration scaling at $B_{\mathrm{key}}=2.0$. T and G denote $10^{12}$ and $10^9$, respectively. K-means distances use the upper bound in Eq.~\eqref{app:eq:supp-kmeans-work}; the DP columns instantiate the transition count and backpointer storage derived above. Qwen3 architecture dimensions are taken from the corresponding released model configurations.}
\label{app:tab:calibration-theoretical-scaling}
\end{table*}

The primary calibration samples 16 length-2,048 windows from the Wikitext-2 training split using seed 42, for 32,768 tokens in total. Windows are processed with batch size one. During a cache-disabled model forward pass, attention hooks capture pre-RoPE keys and accumulate the squared query energy for each RoPE pair, including all query heads that share a KV head. Captured keys are streamed to layer-specific FP32 memory-mapped arrays, while query statistics are accumulated in FP64. The model is released before codebook fitting.

Each layer's 512 RoPE pairs are fitted together in one batched GPU call. For every pair, candidate codebooks at $\mathcal W=\{1,2,4,8\}$ bits are fitted in FP32 by full-batch Lloyd iterations \citep{lloyd1982least}. Each fit uses four seeded greedy k-means++ initializations \citep{arthur2007kmeanspp} and at most 100 iterations. A pair stops updating when its squared center shift is at most $10^{-8}$ times the squared center norm, which corresponds to the relative center-shift threshold $10^{-4}$. Empty clusters are reinitialized with the farthest samples from the same pair, and the restart with the lowest per-pair MSE is retained. The resulting codebooks, per-pair MSE, query-weighted costs, and query statistics are serialized by layer. Finally, the model-wide DP assigns one width to every pair and writes the selected assignment into the \mbox{calibration artifact}.

Table~\ref{app:tab:calibration-stage-profile} profiles the complete Qwen3-8B calibration on one NVIDIA A800 80GB PCIe GPU. Wall time excludes Python dependency import and includes first-use Triton JIT compilation from an empty cache. GPU memory is peak PyTorch-allocated device memory, CPU memory is peak process resident set size, and temporary storage is the logical size of regular files in the output directory, including captured key arrays before cleanup.

\subsection{Final Calibration Artifact Size and Reuse}

Let $M=L H_{\mathrm{KV}}D/2$ be the total number of RoPE-pair sites for $L$ layers, $H_{\mathrm{KV}}$ KV heads, and head dimension $D$, and let $A$ denote the number of target-rate assignments stored in the final artifact. Each pair site stores two FP32 coordinates for every center of each candidate codebook, so the codebook payload is
\begin{equation}
S_{\mathrm{cb}}=8M\sum_{b\in\mathcal W}2^b=2224M\ \text{bytes}.
\end{equation}
Including the serialized layer statistics, pair-index maps, global query statistics, $A$ int16 assignments, and RoPE parameters, the implementation's dense-array payload is
\begin{equation}
S_{\mathrm{art}}(A)=(2528+2A)M+16L+2D+8\ \text{bytes}.
\end{equation}
This count excludes the small NPZ headers and JSON metadata. For Qwen3-8B, $L=36$, $H_{\mathrm{KV}}=8$, $D=128$, and hence $M=18{,}432$. With the primary assignment ($A=1$), the theoretical array payload is 46,633,800 bytes (44.47 MiB). The artifact produced by the configuration above occupies 46,765,866 bytes (44.60 MiB) after the temporary captured-key arrays are removed. Candidate codebooks account for 40,992,768 bytes (39.09 MiB), or 87.7\% of the final directory.

Different global target widths reuse the same candidate codebooks and per-pair error tables: changing the target only reruns the DP and appends one int16 assignment, which costs $2M$ bytes, or 36 KiB for Qwen3-8B. The earlier model-loading, calibration-window preparation, pre-RoPE key capture, and query-statistics work is also target independent and need not be repeated. These preparation stages take 80.08 s, while the four codebook-fitting rows in Table~\ref{app:tab:calibration-stage-profile} total 700.24 s. Together, they account for 780.32 s, or 96.9\% of the 805.53 s end-to-end time; codebook fitting alone is the dominant component at 86.9\%. Thus, only the DP and assignment serialization are target specific, while the main compute and persistent storage costs are paid once and amortized across target-rate assignments.

\subsection{Theoretical Scaling Across Model Sizes}

Using the notation above, all architectures in Table~\ref{app:tab:calibration-theoretical-scaling} use $D=128$. For a $k$-center codebook, greedy k-means++ evaluates $r(k)=2+\lfloor\ln k\rfloor$ candidates at each initialization step. With $N=32{,}768$ calibration tokens, four restarts, and at most 100 Lloyd iterations, the resulting fitting work is bounded in pair--center distance evaluations:
\begin{equation}
\label{app:eq:supp-kmeans-work}
4NM\sum_{b\in\mathcal W}\left[101(2^b)+1+(2^b-1)(r(2^b)+1)\right]
\end{equation}
The $101(2^b)$ term covers 100 Lloyd assignments and one final residual evaluation per restart; the remaining terms cover greedy initialization. This count isolates method-specific codebook fitting; activation capture additionally requires one standard model forward pass over the calibration windows.

Table~\ref{app:tab:calibration-theoretical-scaling} reports this fitting bound together with the DP resource requirements derived above. The tabulated predecessor storage excludes loaded error arrays, rolling workspaces, allocator overhead, and the Python process, which contribute to measured peak CPU memory.

\section{Surrogate Validation}
\label{app:sec:surrogate}

\subsection{Effect of Dropping Cross-Pair Terms}

To isolate the cross-pair terms, we fix Qwen3-8B to the primary $B_{\mathrm{key}}=2.0$ assignment and its fitted codebooks. From held-out Wikitext-2 validation activations, we draw four 512-token windows using seed 2027. Within each window, we sample 1,024 causal query--key pairs, requiring the key index to be at least 16 and the relative distance to be at least 64. Across 36 layers and 32 query heads, this produces 4,718,592 score-error samples.

For a sampled score, suppressing the layer and head indices, let $z_i=D^{-1/2}\mathbf q_{t,i}^{\top}R_{j-t,i}\delta\mathbf k_{j,i,b_i}$ denote pair $i$'s contribution to the score error. We compare $\mathcal J_{\mathrm{full}}=\mathbb E[(\sum_i z_i)^2]$ with $\mathcal J_{\mathrm{add}}=\mathbb E[\sum_i z_i^2]$, where the expectation is the empirical average over the sampled score instances. Both objectives retain the sampled query vectors, fixed-codebook residuals, and finite RoPE offsets. Their difference therefore isolates the empirical cross-pair terms for this fixed assignment.

Across 144 layer--window cells (36 layers and four windows), the cell-wise values of $\mathcal J_{\mathrm{add}}$ and $\mathcal J_{\mathrm{full}}$ have Spearman correlation $\rho=0.969$, Pearson correlation 0.960, and log-space Pearson correlation 0.967. Their model-wide aggregates are 3.9942 and 4.0746, respectively. The signed relative difference, $100(\mathcal J_{\mathrm{add}}-\mathcal J_{\mathrm{full}})/\mathcal J_{\mathrm{full}}$, is $-1.97\%$, with a 10,000-replicate window-bootstrap 95\% interval of $[-2.52\%,-1.42\%]$. The median cell-wise signed bias is $-1.29\%$; the 95th-percentile and maximum absolute biases are 6.19\% and 18.09\%, and the largest layer-averaged signed deviation is $-11.86\%$ at layer 5.

The additive objective is a close model-wide proxy for complete score error. The observed local deviations motivate the equal-budget assignment-ranking experiment.

\subsection{Sensitivity to the Long-Window Approximation}

The main paper's RoPE-averaging-horizon table compares the long-window allocation with 128K, 16K, and one-token horizons. Relative to the long-window setting, the largest absolute differences are 0.51 on Qwen3-8B GPQA and 0.39 on 128K RULER. Equation~\eqref{app:eq:supp-finite-window-cost} defines the finite-horizon cost used for these assignments. Fitted codebooks and the global budget are shared across this comparison.

\subsection{Ranking Equal-Budget Assignments}

The assignment-ranking experiment reuses the fitted Qwen3-8B codebooks and averages exactly four label bits per RoPE pair, corresponding to $B_{\mathrm{key}}=2.0$ and, with the unchanged V format, 2.13 BPE. The four structured candidates are the primary query-weighted model-wide DP, an MSE-only model-wide DP, a query-weighted DP with an equal budget in every layer, and uniform 4-bit labels. The experiment also includes 36 perturbations of the primary assignment. At each of nine requested perturbation fractions (0.5\%, 1\%, 2\%, 4\%, 8\%, 16\%, 32\%, 64\%, and 100\%), four seeded trials select pair sites and randomly permute their assigned widths. Every perturbation preserves the primary assignment's exact global width histogram and bit budget.

For every candidate, we sum the calibration costs $E_{i,b_i}^{(\infty)}$ and measure the complete held-out score error $\mathcal J_{\mathrm{full}}$ using the same four windows and causal query--key samples as above. Across all 40 candidates, the surrogate and complete error have Spearman correlation 0.9931 and Kendall $\tau_b=0.9513$. Among the 21 assignments that change at most 8\% of pair sites, Spearman correlation is 0.9675 and Kendall $\tau_b=0.8952$. The held-out additive and complete errors have Spearman correlation 0.9996.

Table~\ref{app:tab:assignment-ranking-diagnostic} reports the structured candidates. The primary model-wide DP has the lowest complete error among all 40 candidates and in each held-out window individually. Resampling the four windows with replacement 10,000 times gives a 95\% interval of $[0.9921,0.9932]$ for the all-candidate Spearman correlation; the primary assignment ranks first in every resample.

\begin{table}[t]
\centering
{%
\small
\renewcommand{\arraystretch}{1.22}
\tabcolsep=3.2pt
\begin{tabular}{
    l
    S[table-format=1.3]
    S[table-format=1.3]
    S[table-format=2.0]
    S[table-format=2.0]
}
\toprule
Assignment & {Sur.} & {Full} & {Sur. rank} & {Full rank} \\
\midrule
Model-wide DP & 1.000 & 1.000 & 1 & 1 \\
Layer-wise DP & 1.011 & 1.008 & 2 & 2 \\
MSE-only DP & 1.754 & 1.611 & 23 & 23 \\
Uniform 4-bit & 3.610 & 3.194 & 32 & 32 \\
\bottomrule
\end{tabular}
}
\caption{Equal-budget assignment-ranking diagnostic. Sur. and Full are the calibration surrogate and complete held-out score MSE, each normalized to the primary model-wide DP. Ranks are among all 40 structured and perturbed candidates.}
\label{app:tab:assignment-ranking-diagnostic}
\end{table}

These measurements support using the surrogate to select a low-error assignment under a fixed global bit budget.

\subsection{Factorized Query and Residual Moments}

The factorization experiment uses the same four held-out windows and sampled causal query--key positions as the cross-pair experiment. Define the sampled shared-head energy $u_i=\sum_{h\in\mathcal G(i)}\lVert q_{h,i}\rVert_2^2$. For each pair site under the fixed primary assignment, analytical averaging over a full RoPE phase gives the joint-moment cost $\frac{1}{2}\mathbb E[u_i\lVert\delta k_{i,b_i}\rVert_2^2]$. We compare it with the factorized cost $\frac{1}{2}\mathbb E[u_i]\mathbb E[\lVert\delta k_{i,b_i}\rVert_2^2]$ used by~calibration.

Table~\ref{app:tab:factorization-diagnostic} shows that factorization changes the aggregate cost by $-0.056\%$ and preserves the ordering of the 18,432 pair sites with Spearman correlation 0.9995. The median signed site bias is $-0.009\%$; the 95th-percentile and maximum absolute site biases are 3.59\% and 18.86\%.

\begin{table}[t]
\centering
{%
\small
\renewcommand{\arraystretch}{1.22}
\tabcolsep=5.0pt
\begin{tabular}{l S[table-format=-1.3]}
\toprule
Diagnostic & {Value} \\
\midrule
Global relative difference (\%) & -0.056 \\
Window-bootstrap 95\% interval (\%) & \multicolumn{1}{c}{$[-0.068,\ 0.056]$} \\
Pair-site Spearman $\rho$ & 0.9995 \\
Pair-site Pearson $r$ & 0.9997 \\
95th-percentile absolute site bias (\%) & 3.59 \\
\bottomrule
\end{tabular}
}
\caption{Held-out diagnostic of the factorized query/residual moment approximation for the fixed primary assignment. The joint and factorized phase-averaged costs are 16,421.08 and 16,411.84, respectively.}
\label{app:tab:factorization-diagnostic}
\end{table}

Factorization thus preserves both aggregate scale and pair-site ordering closely enough to justify collecting query energy and codebook residual statistics separately \mbox{during calibration}.

\section{Additional Cache Diagnostics}
\label{app:sec:diagnostics}

\subsection{Layerwise Decode Error}

We measure cache-induced attention error across all 36 Qwen3-8B layers at the first decoding step after the first 128K RULER common-word-extraction prompt (130,891 tokens after chat templating). For each method run, a hook captures that run's post-RoPE BF16 prefill keys and values immediately before compression. At every layer, the reference path uses those tensors, the current BF16 K/V state, and exactly the same post-RoPE query as the quantized path to recompute attention in FP32 chunks, after which both outputs pass through the same layer output projection. The reported metric is
\begin{equation}
\label{app:eq:supp-layerwise-relative-error}
\operatorname{RelL2}_{\ell}=\frac{\lVert o_{\ell}^{\mathrm{quant}}-o_{\ell}^{\mathrm{BF16}}\rVert_2}{\lVert o_{\ell}^{\mathrm{BF16}}\rVert_2},
\end{equation}
where each projected output is flattened over the batch, token, and hidden dimensions. Both paths use the same incoming query and prefill states; the reported error is local to the cache approximation. All configurations use $B_{\mathrm{key}}=2.0$ and the same $G_{\mathrm{value}}=64$/FP8 value format. The MSE-only configuration reuses \method{}'s pair codebooks and model-wide bit budget, changing only the allocation cost from query-weighted error to unweighted codebook MSE. All seven runs produce the same first decoded token.

\begin{figure*}[t]
\centering
\includegraphics[width=0.94\textwidth]{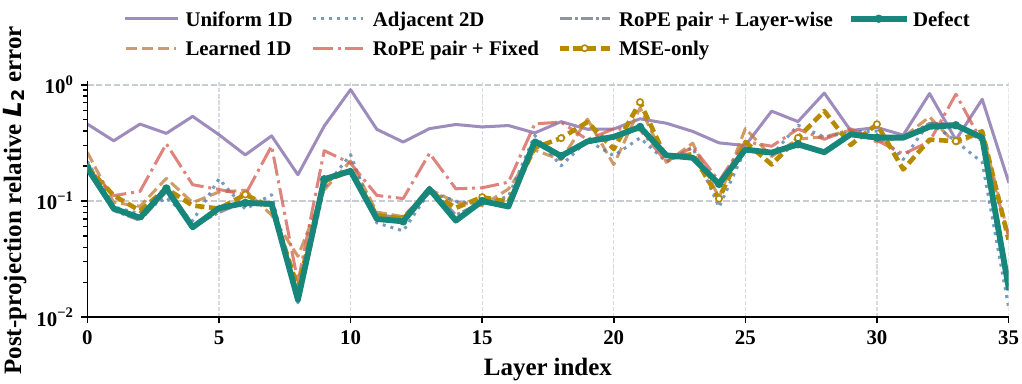}
\caption{Cache-induced error across all Qwen3-8B layers at the first decode step after a 128K RULER prompt. Each point is the relative L2 error between projected quantized-cache and BF16-cache attention outputs, conditioned on the same query and captured prefill K/V. All methods use the same key and value rates; MSE-only changes only the allocation objective relative to~\method{}.}
\label{app:fig:layerwise-decode-error}
\end{figure*}

Figure~\ref{app:fig:layerwise-decode-error} reports the first decode step for one 130,891-token prompt. Learned pair representations have lower layerwise errors than uniform scalar quantization. Query weighting gives a median error of 0.186, compared with 0.184 for MSE-only allocation, while reducing mean relative error from 0.223 to 0.206 and maximum layer error from 0.709 to 0.448.

These results indicate that learned pair representations reduce local cache error broadly. Query weighting lowers the mean and maximum layer error in this measured decode~step.

\subsection{Value-Metadata Precision}

We isolate the error introduced by metadata storage using projected V-cache values from all 36 layers of the same four held-out windows, totaling 75,497,472 scalars. Each token and KV head is divided into 64-feature groups. FP32 group extrema determine the int2 labels, after which the affine scale and zero point are stored in FP32, FP16, or FP8 E4M3FNUZ and used for reconstruction. The runtime follows the same order: label selection precedes the metadata cast.

Table~\ref{app:tab:value-metadata-diagnostic} reports a 4.30\% increase in total reconstruction MSE for FP8 metadata relative to FP32 metadata. The metadata-only perturbation is 4.48\% of the underlying int2 quantization MSE. The largest observed absolute V value and zero point are 79.0, and the largest scale is 33.79, all below the FP8 maximum finite magnitude of 240; no sampled metadata overflows or nonzero values underflow to zero.

\begin{table}[t]
\centering
{%
\small
\renewcommand{\arraystretch}{1.22}
\tabcolsep=3.8pt
\begin{tabular}{l S[table-format=1.6] S[table-format=1.5] S[table-format=1.5]}
\toprule
Metadata & {Total MSE} & {$\Delta$MSE (\%)} & {Metadata/int2 (\%)} \\
\midrule
FP32 & 0.862776 & 0.00000 & 0.00000 \\
FP16 & 0.862780 & 0.00045 & 0.00013 \\
FP8 & 0.899836 & 4.29538 & 4.47850 \\
\bottomrule
\end{tabular}
}
\caption{Effect of storing the affine scale and zero point at different precisions for per-token, 64-feature V-cache int2 groups. $\Delta$MSE is the total reconstruction-MSE increase relative to FP32 metadata; Metadata/int2 is the metadata-only perturbation MSE divided by the FP32-metadata int2 quantization MSE.}
\label{app:tab:value-metadata-diagnostic}
\end{table}

FP8 metadata therefore introduces a controlled secondary error relative to the underlying int2 quantization while providing the compact metadata format used by the \mbox{deployed cache}.

\section{Component Ablations}
\label{app:sec:ablations}

\subsection{Representation and Cache Settings}

The main-paper method ablation uses the same Qwen3-8B checkpoint, Wikitext-2 calibration windows, 32-token sink, 128-token recent region, and 128-token pages in every row. Per-Token applies affine int2 independently to each token and KV head for both K and V, with one BF16 scale and zero point over 128 features. Uniform 1D fits each key channel with min--max uniform codebooks, while Learned 1D uses Lloyd-fitted scalar codebooks; both choose among 1-, 2-, 4-, and 8-bit scalar candidates under a model-wide average of 2 bits per key scalar. Adjacent 2D instead groups $(0,1),(2,3),\ldots$ within each head and assigns 1-, 2-, 4-, or 8-bit labels under a model-wide average of 4 bits per pair. RoPE-pair rows use the split-half pairs $(d,d+D/2)$: Fixed assigns every pair 4 bits, Layer solves a separate 4-bit-average budget in every layer, and Model solves one 4-bit-average budget over the complete model. Except for the explicitly MSE-only objective ablation, all mixed assignments use query-weighted codebook error. The 64/FP8 and 128/BF16 V formats both use int2 labels and spend 0.25 metadata bits per scalar.

The main paper reports the complete quality--rate sweep, including the primary $(B_{\mathrm{key}},G_{\mathrm{value}})=(2.0,64)$ and \method$+$ $(3.0,16)$ operating points, together with sink/recent sensitivity and finite-RoPE-horizon comparisons. Their numerical tables remain in the main paper. The repository reproduction guide maps each setting to its calibration and evaluation commands.

For pair codebooks, the command-line \texttt{--target-bits} argument is the average label width per pair, equal to $2B_{\mathrm{key}}$. The primary setting therefore uses \texttt{--target-bits 4}; \method$+$ uses \texttt{--target-bits 6 --value-group-size 16}. Scalar-codebook ablations interpret the target as bits per scalar and use \texttt{--target-bits 2}. Both 64/FP8 and 128/BF16 value formats contribute 0.25 metadata bits per value scalar, giving 2.125 historical-cache BPE with \mbox{$B_{\mathrm{key}}=2.0$}.

\subsection{Allocation under Tight Key Budgets}
\label{app:sec:low-budget-allocation}

We evaluate the independent contributions of allocation scope and query weighting on Llama-3.1-8B using 128K RULER. The fitted codebooks are held fixed, and the average key budget is set to $B_{\mathrm{key}}\in\{1.75,1.50,1.25\}$ bits per scalar. At each budget, we compare model-wide dynamic programming with query-energy-weighted costs, layer-wise dynamic programming with the same costs, and model-wide dynamic programming with reconstruction-MSE costs. These comparisons isolate the allocation decisions made from the same candidate representations.

\begin{table}[t]
\centering
\small
\setlength{\tabcolsep}{4pt}
\renewcommand{\arraystretch}{1.15}
\begin{tabular}{@{}lrrr@{}}
\toprule
 & \multicolumn{3}{c}{$B_{\mathrm{key}}$ (bits per scalar)} \\
\cmidrule(l){2-4}
Allocation & 1.75 & 1.50 & 1.25 \\
\midrule
Model DP + query energy & \textbf{69.42} & \textbf{68.33} & \textbf{67.26} \\
Layer DP + query energy & 67.09 & 65.25 & 62.70 \\
Model DP + MSE & 59.29 & 53.44 & 47.58 \\
\bottomrule
\end{tabular}
\caption{Llama-3.1-8B RULER-128K scores under tight key budgets. All allocation variants reuse the same fitted codebooks. Model and Layer denote model-wide and layer-wise dynamic programming, respectively.}
\label{app:tab:low-budget-allocation}
\end{table}

Table~\ref{app:tab:low-budget-allocation} shows that query-weighted model-wide allocation achieves the highest score at all three budgets. Its gains over query-weighted layer-wise allocation increase from 2.33 points at $B_{\mathrm{key}}=1.75$ to 3.08 points at 1.50 and 4.56 points at 1.25. Relative to model-wide MSE allocation, the gains are 10.13, 14.89, and 19.68 points, respectively. The widening gaps at tighter budgets support both allocating precision across layers and weighting fitted-codebook residuals by query energy.

\section{Baseline Quality Comparisons}
\label{app:sec:blockgtq}

\subsection{CommVQ on Long-Context Retrieval}

We compare \method{} with the 1-bit and 2-bit CommVQ configurations on Llama-3.1-8B using RULER at 128K context length \citep{li2025commvq}. Table~\ref{app:tab:commvq-ruler-128k} reports the historical-cache BPE of each configuration together with its retrieval score. \method{} achieves 70.16 at 2.13 BPE, exceeding CommVQ-2bit by 5.49 points at a 0.20-BPE lower rate. CommVQ-1bit achieves 42.51 at 1.20 BPE. These operating points extend the comparison of long-context quality and historical-cache~storage.

\begin{table}[t]
\centering
\small
\renewcommand{\arraystretch}{1.15}
\begin{tabular}{@{}lrr@{}}
\toprule
Method & BPE & RULER-128K \\
\midrule
CommVQ-1bit & 1.20 & 42.51 \\
CommVQ-2bit & 2.33 & 64.67 \\
\rowcolor{gray!12}\method{} & 2.13 & \textbf{70.16} \\
\bottomrule
\end{tabular}
\caption{Llama-3.1-8B RULER-128K comparison with CommVQ. BPE denotes the asymptotic historical-cache rate including proportional metadata.}
\label{app:tab:commvq-ruler-128k}
\end{table}

\subsection{Block-GTQ with Long-Context Prefill}
\label{app:sec:blockgtq-long-prefill}

This configuration uses 2,048 Wikitext-2 calibration tokens, quantizes all tokens, and follows the repository's recommended long-context prefill for contexts above 64K. Tables~\ref{app:tab:blockgtq-ruler} and~\ref{app:tab:blockgtq-reasoning} report this configuration.

\begin{table}[!b]
\centering
{%
\small
\renewcommand{\arraystretch}{1.45}
\tabcolsep=3.6pt
\begin{tabular}{
    c |
    l
    c |
    *{4}{S[table-format=2.2]}
}
\toprule
 & {Method} & {BPE} & {32K} & {64K} & {128K} & {Avg.} \\
\midrule
\multirow{2}{*}{\rotatebox[origin=c]{90}{Q3-8B}}
 & Block-GTQ (K2V2) & 4.35 & 74.38 & 64.65 & 53.49 & 64.18 \\
 & \cellcolor{gray!12}\method
 & \cellcolor{gray!12}2.13
 & \cellcolor{gray!12}\bfseries 75.54
 & \cellcolor{gray!12}\bfseries 65.43
 & \cellcolor{gray!12}\bfseries 64.03
 & \cellcolor{gray!12}\bfseries 68.33 \\
\bottomrule
\end{tabular}
}
\caption{Qwen3-8B RULER comparison with concurrent work using 20 examples per subtask. Block-GTQ uses its nominal K2V2 setting; BPE includes FP16 norms and the active fused nibble layout. Each length averages the same 13 subtasks; Avg. averages the three unrounded length scores.}
\label{app:tab:blockgtq-ruler}
\end{table}

\begin{table}[!b]
\centering
{%
\small
\renewcommand{\arraystretch}{1.45}
\tabcolsep=3.6pt
\begin{tabular}{
    c |
    l
    c |
    *{4}{S[table-format=2.2]}
}
\toprule
 & {Method} & {BPE} & {AIME} & {LCB} & {GPQA} & {Avg.} \\
\midrule
\multirow{2}{*}{\rotatebox[origin=c]{90}{Q3-8B}}
 & Block-GTQ (K2V2) & 4.35 & 54.44 & 37.14 & 57.58 & 49.72 \\
 & \cellcolor{gray!12}\method
 & \cellcolor{gray!12}2.13
 & \cellcolor{gray!12}\bfseries 63.33
 & \cellcolor{gray!12}\bfseries 46.29
 & \cellcolor{gray!12}\bfseries 58.08
 & \cellcolor{gray!12}\bfseries 55.90 \\
\bottomrule
\end{tabular}
}
\caption{Qwen3-8B long-reasoning comparison with concurrent work. Block-GTQ uses its nominal K2V2 setting; BPE includes FP16 norms and the active fused nibble layout. AIME is averaged over three runs; LCB is LiveCodeBench v6. Avg. averages the three task scores.}
\label{app:tab:blockgtq-reasoning}
\end{table}

Block-GTQ is a RoPE-aware KV-cache quantization method that allocates key precision across two-dimensional RoPE blocks using marginal query/key statistics and TQ-MSE distortion \citep{liang2026blockgtq}. The Qwen3-8B evaluation covers the same RULER lengths and long-reasoning benchmarks as the main comparison; RULER uses 20 examples per subtask for both Block-GTQ and \method{}.

We evaluate Block-GTQ's nominal K2V2 configuration, which assigns an average of 2 label bits to K and 2 bits to V. The evaluated local runtime encodes post-RoPE K/V and attends directly over a fused packed cache. Its active decoder stores 1--4-bit K segments and all V labels in 4-bit nibbles, 5--8-bit K segments as bytes, and one FP16 norm per used K-width segment and V vector. For the evaluated Qwen3-8B allocation, this is 4.346 logical BPE, reported as 4.35 under the paper's rate convention; widest-head tensor padding raises the physical allocation to 4.53 BPE. Separate exact-width K and 2-bit V packing utilities represent the quantized values in 2.395 logical BPE; the evaluated fused decoder uses the 4.35-BPE layout. Under the matched 20-example RULER protocol, Block-GTQ averages 64.18, compared with 68.33 for \method{}. Across the three long-reasoning tasks, \method{} is 8.89 points higher on AIME, 9.15 points higher on LiveCodeBench, and 0.50 points higher on GPQA, improving the three-task average by 6.18 points for this configuration.

\subsection{Block-GTQ with Matched Calibration and Dense Regions}
\label{app:sec:blockgtq-matched}

We also evaluate Qwen3-8B with Block-GTQ's original prefill path, using 32,768 Wikitext-2 calibration tokens and retaining 32 sink tokens and 128 recent tokens for both methods. This comparison aligns the calibration-token budget and dense-cache regions. The historical-cache rates are 4.35 BPE for Block-GTQ and 2.13 BPE for \method{}; the rate convention accounts for the fixed dense regions through \mbox{measured storage}.

\begin{table}[t]
\centering
\small
\setlength{\tabcolsep}{4pt}
\renewcommand{\arraystretch}{1.15}
\begin{tabular}{@{}lrrrr@{}}
\toprule
Method & BPE & GPQA & LCB & RULER-128K \\
\midrule
Block-GTQ & 4.35 & \textbf{58.08} & 45.14 & \textbf{64.32} \\
\rowcolor{gray!12}\method{} & 2.13 & \textbf{58.08} & \textbf{46.29} & 64.15 \\
\bottomrule
\end{tabular}
\caption{Qwen3-8B comparison with 32,768 Wikitext-2 calibration tokens, 32 sink tokens, and 128 recent tokens for both methods. Block-GTQ uses its original prefill path. BPE measures the historical-cache rate.}
\label{app:tab:blockgtq-matched}
\end{table}

Table~\ref{app:tab:blockgtq-matched} reports equal GPQA scores of 58.08. \method{} scores 1.15 points higher on LiveCodeBench, and Block-GTQ scores 0.17 points higher on RULER-128K. Thus, the two methods achieve comparable quality under these matched settings, with \method{} using 49.0\% of Block-GTQ's historical-cache rate. The comparison jointly changes the Block-GTQ prefill path, calibration-token count, and dense retention, and measures their combined configuration.

\section{Additional InfiniteBench Evaluation}
\label{app:sec:infinitebench}

\begin{table*}[!t]
\centering
{%
\small
\renewcommand{\arraystretch}{1.30}
\tabcolsep=2.8pt
\begin{tabular}{
    c |
    l
    c |
    *{6}{S[table-format=2.2]}
    S[table-format=-1.2]
}
\toprule
 & {Method} & {BPE} & {LongDialogue QA} & {LongBook Choice} & {LongBook QA EN} & {LongBook Summary} & {LongBook QA ZH} & {Avg.} & {Drop} \\
\midrule
\multirow{2}{*}{\rotatebox[origin=c]{90}{Q3-8B}}
 & Original & 16.00 & 20.00 & 63.33 & 10.12 & 31.66 & 17.95 & 28.61 & 0.00 \\
 & \cellcolor{gray!12}\method
 & \cellcolor{gray!12}\bfseries 2.13
 & \cellcolor{gray!12}16.67
 & \cellcolor{gray!12}63.33
 & \cellcolor{gray!12}10.24
 & \cellcolor{gray!12}30.64
 & \cellcolor{gray!12}17.54
 & \cellcolor{gray!12}27.68
 & \cellcolor{gray!12}-0.93 \\
\midrule
\multirow{2}{*}{\rotatebox[origin=c]{90}{L3-8B}}
 & Original & 16.00 & 20.00 & 73.33 & 19.09 & 31.07 & 22.54 & 33.21 & 0.00 \\
 & \cellcolor{gray!12}\method
 & \cellcolor{gray!12}\bfseries 2.13
 & \cellcolor{gray!12}20.00
 & \cellcolor{gray!12}73.33
 & \cellcolor{gray!12}16.90
 & \cellcolor{gray!12}25.02
 & \cellcolor{gray!12}21.85
 & \cellcolor{gray!12}31.42
 & \cellcolor{gray!12}-1.79 \\
\bottomrule
\end{tabular}
}
\caption{InfiniteBench results on the first 30 examples of each selected task. Original uses a BF16 KV cache; \method{} uses the primary $(B_{\mathrm{key}},G_{\mathrm{value}})=(2.0,64)$ configuration. Avg. is the unweighted mean of the five task scores; Drop is its signed change relative to Original.}
\label{app:tab:infinitebench-long-tasks}
\end{table*}

InfiniteBench includes synthetic retrieval, mathematical reasoning, code execution, and long-document understanding tasks \citep{zhang2024infinitebench}. Its needle-in-a-haystack retrieval tasks overlap with the retrieval capability already measured by RULER, while its mathematical and programming tasks overlap with AIME and LiveCodeBench. To complement those evaluations, we focus on LongDialogue QA, LongBook Choice, LongBook QA EN, LongBook Summary, and LongBook QA ZH.

Table~\ref{app:tab:infinitebench-long-tasks} compares the Original BF16 cache with the primary \method{} configuration, $(B_{\mathrm{key}},G_{\mathrm{value}})=(2.0,64)$, for Qwen3-8B and Llama-3.1-8B-Instruct.

Across the five tasks, \method{} obtains macro averages of 27.68 versus 28.61 for Qwen3-8B and 31.42 versus 33.21 for Llama-3.1-8B-Instruct, gaps of only 0.93 and 1.79 points. It matches or exceeds Original on two of the five tasks for each model. Thus, the primary compressed-cache configuration preserves most of the full-precision performance on these complementary long-dialogue and \mbox{long-document evaluations}.

\section{Implementation and Baseline Configurations}
\label{app:sec:protocol}

\subsection{Evaluation and Calibration Protocol}

For the controlled comparison between Original and \method{}, both systems use BF16 model weights from the same checkpoint, tokenizer, RoPE configuration, prompts, and generation settings. They differ only in cache representation and attention implementation. Original retains a BF16 KV cache and uses FlashAttention-2 \citep{dao2024flashattention2}. Offline calibration draws the 32,768-token Wikitext-2 sample described in the main paper using seed 42 \citep{merity2017pointer}; the sample is disjoint from all evaluation inputs and targets.

The calibration-corpus ablation draws its non-Wikitext windows from revision \texttt{ab2a40d258a6} of Llama-Nemotron-Post-Training-Dataset using seed 42. Each split is sampled independently from complete JSONL records, rendered with the Qwen3 chat template, and divided into 2,048-token chunks. The Code+Math profile uses five Code and eleven Math chunks; Math+Science uses eight chunks from each split; Math-only and Chat-only use sixteen chunks from the named split. Every profile therefore contains the same 32,768 calibration tokens as the Wikitext-2 setting.

RULER runs use the OpenCompass harness and its default 100 examples per subtask \citep{2023opencompass,hsieh2024ruler}. At each context length, the reported score aggregates five task families: common-word extraction, frequent-word extraction, needle-in-a-haystack retrieval, question answering, and variable tracking. Qwen3 uses static YaRN scaling at 128K \citep{peng2024yarn}. All RULER methods use greedy decoding. Long-reasoning evaluation covers the 30-problem AIME 2026 release \citep{maa2026aime,dekoninck2026matharena}, LiveCodeBench with OpenCompass's \texttt{release\_version=v6} configuration \citep{jain2024livecodebench}, and GPQA-Diamond \citep{rein2024gpqa}. AIME reports mean accuracy over three runs; every other reported experimental configuration is run once. LiveCodeBench reports pass@1, and GPQA reports answer accuracy. For these three long-reasoning tasks, all cache methods receive the same prompts and sampling configuration: temperature 0.6, top-$p$ 0.95, top-$k$ 20, and at most 32,768 generated tokens.

The InfiniteBench evaluation uses the official OpenCompass task configurations and evaluators for LongDialogue QA, LongBook Choice, LongBook QA EN, LongBook Summary, and LongBook QA ZH \citep{zhang2024infinitebench,2023opencompass}. We evaluate the first 30 examples of each task for Qwen3-8B and Llama-3.1-8B-Instruct and run each cache configuration once. Task scores retain their native evaluator scales, and the reported average is the unweighted mean of the five unrounded task scores.

The Block-GTQ K2V2 length sweep in Section~\ref{app:sec:blockgtq-long-prefill} uses 20 examples for each of the same 13 RULER subtasks at each length for both Block-GTQ and \method{}. Its reasoning results use the full evaluation sets. Section~\ref{app:sec:blockgtq-matched} evaluates a separate configuration with Block-GTQ's original prefill, 32,768 calibration tokens, and matched 32-token sink and 128-token recent regions.

\subsection{Runtime Protocol}

Runtime measurements use one NVIDIA A800 80GB PCIe GPU. Batch-sweep workloads contain 512 prompt tokens and 512 generated tokens; context sweeps use batch 1 and generate 1,024 tokens. Each point runs in a fresh process using the same deterministic prompt expanded to the requested length. Within that process, the identical configuration is executed twice with cache state reinitialized; the first execution absorbs kernel compilation and the second is reported. CUDA synchronization brackets each timed region, which includes cache construction and generation. PyTorch peak-allocation statistics are reset before the reported execution, after which we record peak allocated memory and persistent storage. Pairwise speedups are computed only at workload points completed by both methods. Figure~1(c) is a complete-system comparison using each representation's own execution path.

\subsection{Evaluation Provenance}

All baseline scores in the main-paper tables and the Block-GTQ comparison come from local runs. Local adapters align task prompts and evaluators. Each method retains its deployed metadata, dense regions, page/group structure, and available released kernels. The evaluated methods are KIVI \citep{liu2024kivi}, ChanMix \citep{liao2026chanmix}, Kitty \citep{xia2026kitty}, TurboQuant \citep{zandieh2026turboquant}, CommVQ \citep{li2025commvq}, and Block-GTQ \citep{liang2026blockgtq}. Table~\ref{app:tab:baseline-source-provenance} records their external source bases and implementations, while Table~\ref{app:tab:baseline-cache-config} records the cache formats. The repository organizes the evaluation adapters under \path{defect/baselines/} and records experiment-to-command mappings and artifact availability in \path{docs/reproduction.md}.

\begin{table*}[!t]
\centering
{%
\small
\renewcommand{\arraystretch}{1.20}
\tabcolsep=4.0pt
\begin{tabular}{@{}p{0.13\textwidth} p{0.27\textwidth} p{0.52\textwidth}@{}}
\toprule
Method & Upstream source and version & Evaluated implementation \\
\midrule
KIVI
& \url{github.com/jy-yuan/KIVI}; revision \texttt{876b4d2d08e3}
& Released packed Triton quantizer and CUDA GEMV, with local Qwen3/Llama interface support. \\
ChanMix
& \url{github.com/cxiliao/ChanMix}; revision \texttt{29d7b4d6ec92}
& Released cache implementation with local model-interface and evaluation-harness adaptations. \\
Kitty
& \url{github.com/Summer-Summer/Kitty}; revision \texttt{dfd2c07b407d}
& Released cache implementation with local model-interface and evaluation-harness adaptations. \\
TurboQuant
& vLLM v0.25.1
& \texttt{turboquant\_3bit\_nc} implementation shipped in the vLLM wheel. \\
CommVQ
& \url{github.com/UMass-Embodied-AGI/CommVQ}; revision \texttt{d1f0377429b3}
& Runtime--storage configuration: official Llama3.1-8B-Instruct 1-bit model (revision \texttt{d036b14bfb44}) and key codebook (revision \texttt{c63e4a3ec103}), with \texttt{quant\_bits=1}, Transformers 4.45.1, and released Triton inference. Section~\ref{app:sec:blockgtq} also reports 1-bit and 2-bit RULER quality results. \\
Block-GTQ
& \url{github.com/JIA-Lab-research/blockgtq}; revision \texttt{3fe14e7d4b8a}
& Released allocation and TQ-MSE codebooks with Qwen3 Q/K-normalization, RoPE-base, batched long-context prefill, and runtime-layout fused-nibble decode adaptations. \\
\bottomrule
\end{tabular}
}
\caption{External source bases and implementations used for the locally reproduced baselines.}
\label{app:tab:baseline-source-provenance}
\end{table*}

\subsection{Cache Formats and Rate Accounting}

Table~\ref{app:tab:baseline-cache-config} records the operating points used in the main paper. Historical K and V contain equal numbers of scalars, and BPE is their arithmetic-mean rate across all layers. It includes packed labels and length-proportional quantization metadata but excludes dense sink, recent, and staging regions; static codebooks and allocation metadata; page tables; allocator padding; and model weights. Measured persistent KV-cache storage includes the cache-related allocations excluded from this asymptotic rate. Figure~1(c) subtracts the shared model weights, whereas peak-memory measurements include the model and transient allocations. ``No sink'' denotes the absence of a separately protected dense prefix at runtime. The \texttt{sink1} token in a ChanMix calibration filename refers to retrieval-head calibration and does not create a runtime sink~buffer.

\begin{table*}[!t]
\centering
{%
\small
\renewcommand{\arraystretch}{1.15}
\tabcolsep=3.0pt
\begin{tabular}{l p{0.19\textwidth} p{0.17\textwidth} p{0.20\textwidth} p{0.17\textwidth} c}
\toprule
Method & Historical K & Historical V & Dense cache & Quantization metadata & BPE \\
\midrule
\method{}
& RoPE-pair labels; 1/2/4/8-bit allocation; $B_{\mathrm{key}}=2.0$
& Per-token affine int2 ($G_{\mathrm{value}}=64$)
& 32-token BF16 sink; 128-token BF16 recent region; 128-token page
& K codebooks and allocation; V FP8 scale/zero
& 2.13 \\
KIVI
& Per-channel int2; 32-token groups
& Per-token int2; 32-feature groups
& No sink; 128-token FP16 residual
& FP16 scale/min per group
& 3.00 \\
ChanMix
& 2/4-bit heads plus 1/3-bit channel reallocation; 32-token groups
& 2/4-bit heads; 32-feature groups
& No sink; 128-token FP16 residual
& FP8 scale/zero per group
& 3.09 \\
Kitty
& int2 base; 12.5\% channels boosted to int4; 128-token pages
& Per-token int2; 128-token pages
& 32-token FP16 sink; K Q-buffer; V local and Q-buffers
& FP16 scale/zero; uint8 K channel indices
& 2.41 \\
TurboQuant
& 3-bit labels; one FP16 norm per token/head
& 3-bit labels; one FP16 scale/zero per token/head
& No sink/recent; 16-token pages; four Qwen3 boundary layers in BF16
& FP16 norm or scale/zero
& 4.61$^{\dagger}$ \\
Block-GTQ
& K2 allocation; 1--4-bit segments in nibbles and 5--8-bit segments in bytes
& Uniform 2-bit TQ-MSE labels stored in nibbles
& Long-context prefill: all tokens quantized; matched setting: 32 sink/128 recent tokens
& FP16 norm per K width segment and V vector; widest-head padded tensors
& 4.35$^{\ddagger}$ \\
\bottomrule
\end{tabular}
}
\caption{Cache formats and reported rates for the locally reproduced baselines; metadata, dense regions, and page/group structures are method specific. BPE is the asymptotic full-model rate over the historical region, including packed labels and length-proportional quantization metadata but excluding dense buffers and static artifacts. $^{\dagger}$TurboQuant retains four Qwen3-8B boundary layers in BF16; its quantized-layer payload is 3.19 BPE. $^{\ddagger}$Block-GTQ is reported under the active fused nibble layout; exact-width packing of the same quantized values would use 2.40 logical BPE but is not consumed by that decoder.}
\label{app:tab:baseline-cache-config}
\end{table*}

\textbf{Defect.}
The deployed cache uses 128-token pages, 32 fixed BF16 sink tokens, and 128 fixed BF16 recent tokens. A separate incomplete-page staging workspace is not counted as part of the retained recent region. Historical K labels target $B_{\mathrm{key}}$ bits per scalar. Historical V uses per-token affine int2 groups of $G_{\mathrm{value}}$ features, each with an FP8 scale and zero point. The primary $(B_{\mathrm{key}},G_{\mathrm{value}})=(2.0,64)$ setting costs $[B_{\mathrm{key}}+2+16/G_{\mathrm{value}}]/2=2.125$ BPE, reported as 2.13~BPE.

\textbf{KIVI.}
Keys use per-channel int2 with groups of 32 tokens; values use per-token int2 with groups of 32 features. Each group stores an FP16 scale and minimum, so either tensor costs $2+32/32=3$ bits per scalar. There is no sink. The FP16 residual length is 128. The key tail is flushed in 128-token chunks and therefore contains 0--127 live tokens, whereas values retain the latest 128 tokens. The released CUDA GEMV requires FP16 inputs and metadata.

\textbf{ChanMix.}
Both tensors start at 2 bits. Globally selected KV heads---29.7\% after integer rounding of the 30\% setting for the evaluated Llama models---are promoted to 4 bits. Among the remaining key channels, calibrated low- and high-range channels are paired at 1 and 3 bits without changing their aggregate payload. Values do not use this 1/3-bit reallocation. K metadata groups 32 tokens by one channel, while V metadata groups one token by 32 channels; both use an FP8 scale and zero point. The resulting rate is 3.09 BPE. A 128-token FP16 residual is retained, with at most one 32-token K quantization group in staging, and there is no runtime sink.

\textbf{Kitty.}
Pages contain 128 tokens, and the first 32 tokens remain FP16 sinks. K stores an int2 base for every channel and adds two high bits to the selected 12.5\% of channels. Per page and head, it also stores FP16 scale/zero pairs for every channel and one uint8 channel index per channel. This costs $2+0.125\times2+32/128+8/128=2.5625$ bits per key scalar. V uses per-token int2 with an FP16 scale and zero point per token and head, costing $2+32/128=2.25$ bits per scalar. Their average is 2.41 BPE. K has an FP16 Q-buffer with at most 127 live tokens. V has a 128-token FP16 circular local buffer plus an FP16 Q-buffer with at most 127 live tokens before a page flush.

\textbf{TurboQuant.}
The evaluated preset stores a 3-bit K label per coordinate plus one FP16 norm per token and head. For V, it stores a 3-bit label plus one FP16 scale and zero point per token and head. At head dimension 128, the quantized-layer rate is $[3+16/128+3+32/128]/2=3.1875$, or 3.19 BPE. The format uses 16-token vLLM paged-cache blocks and no sink or recent buffer. vLLM's boundary protection leaves Qwen3-8B layers 0, 1, 34, and 35 in BF16. Averaging the 32 quantized layers and four BF16 layers gives $[32\times3.1875+4\times16]/36=4.6111$, reported as 4.61 full-model BPE in the main paper. The server uses BF16 model weights, static YaRN to 128K, \texttt{max\_num\_seqs=64}, \texttt{max\_num\_batched\_tokens=16384}, chunked prefill, and GPU-memory utilization 0.92.

\textbf{Block-GTQ.}
We use the public repository at revision \texttt{3fe14e7d4b8a} with local compatibility adaptations for the evaluated runtime. The adapter applies Qwen3's Q/K normalization before collecting calibration activations, passes the model's RoPE base to the allocator, and adds batched long-context prefill plus a runtime-layout fused decode kernel. For the long-context-prefill configuration in Section~\ref{app:sec:blockgtq-long-prefill}, calibration uses 2,048 tokens from the repository's bundled Wikitext-2 training text; statistics are collected after Q/K normalization and RoPE, and the resulting allocation is reused for every task. The K2V2 configuration assigns 1--8 bits per coordinate across the 64 key RoPE blocks in each layer and KV head, targeting 2.0 label bits per key scalar, while values use the released uniform 2-bit TQ-MSE quantizer. This long-context-prefill configuration quantizes all tokens. The matched configuration in Section~\ref{app:sec:blockgtq-matched} uses 32,768 calibration tokens and retains 32 sink and 128 recent tokens. The active fused layout uses nibble storage for 1--4-bit K segments and V, byte storage for 5--8-bit K segments, and one FP16 norm per K-width segment and V vector. Its logical rate is 4.35 BPE and its padded allocation is 4.53 BPE. Tight exact-width packing represents the same quantized values in 2.40 logical BPE. The reported evaluation uses the fused 4.35-BPE layout.

\subsection{Software Environment}

Table~\ref{app:tab:software-environment} reports the installed versions used for the actual runs. Defect, Original, KIVI, ChanMix, and Kitty share the main evaluation environment, which additionally uses SciPy 1.17.1 and Accelerate 1.14.0. TurboQuant uses a separate vLLM environment with its required cache-backend stack. Kitty runs import its source through the main environment.

\noindent\begin{minipage}{\columnwidth}
\centering
{%
\small
\renewcommand{\arraystretch}{1.30}
\tabcolsep=7.0pt
\begin{tabular}{l c c}
\toprule
Package & Main eval. & TurboQuant \\
\midrule
Python & 3.12.13 & 3.13.5 \\
PyTorch & 2.13.0+cu130 & 2.11.0+cu130 \\
Transformers & 4.56.2 & 5.14.1 \\
Tokenizers & 0.22.1 & --- \\
Triton & 3.7.1 & 3.6.0 \\
OpenCompass & 0.5.2 & --- \\
Datasets & 2.21.0 & --- \\
NumPy & 1.26.4 & 2.4.6 \\
vLLM & --- & 0.25.1 \\
\bottomrule
\end{tabular}
}
\captionof{table}{Installed dependency versions used for evaluation. A dash marks a package not used by that environment.}
\label{app:tab:software-environment}
\end{minipage}

\FloatBarrier
\end{document}